\documentclass[10pt,twocolumn,letterpaper]{article}
\ifdefined\pdfsuppressptexinfo\pdfsuppressptexinfo=-1\fi  %
\usepackage{sfstyle}
\usepackage[T1]{fontenc}

\usepackage{cuted} %

\usepackage{currfile} %

\usepackage{caption} %

\usepackage{amsmath,amssymb}
\usepackage{booktabs}
\usepackage{placeins}
\usepackage{multirow}
\usepackage{makecell}
\usepackage{algorithm}
\usepackage{algpseudocode}
\usepackage{xspace}
\usepackage{bm}

\newcommand{\ours}{SliderField\xspace}
\newcommand{\oursrow}{\textbf{SliderField} (Ours)}  %
\newcommand{\sUB}{\emph{UniSlider 4-step}\xspace}
\newcommand{\sGe}{\emph{GRAG 8-step}\xspace}
\newcommand{\sGt}{\emph{GRAG 24-step}\xspace}
\newcommand{\sDoF}{\emph{Depth of field}\xspace}
\newcommand{\sFace}{\emph{Faces}\xspace}
\newcommand{\sVid}{\emph{Video}\xspace}

\usepackage{tikz}
\usetikzlibrary{calc}
\usepackage{xcolor}

\usepackage{microtype}
\renewcommand{\paragraph}[1]{\par\vspace{.3em}\noindent\textbf{#1}\ }  %
\makeatletter\let\rowsinput\@@input\makeatother  %
\makeatletter
\def\sfsection{\@startsection {section}{1}{\z@}{-7pt plus -2pt minus -2pt}{4pt} {\large\bf}}
\def\sfsubsection{\@startsection {subsection}{2}{\z@}{-6pt plus -2pt minus -2pt}{3pt} {\elvbf}}
\def\abstract{\centerline{\large\bf Abstract}\vspace*{6pt}\noindent\it\ignorespaces}

\makeatother

\usepackage{afterpage}  %
\newcommand{\authorblock}{%
Yu Duan$^{1,3}$\thanks{Work done during an internship at Adobe.}\quad
Silong Yong$^{2,3}$\footnotemark[1]\quad
Soo Ye Kim$^{3}$\quad
Yilin Wang$^{3}$\quad
Zhixin Shu$^{3}$\\
Tianyu Wang$^{3}$\quad
Mang Tik Chiu$^{3}$\quad
Xu Ma$^{3}$\quad
Ayush Shrivastava$^{3}$\quad
Ding Liu$^{3}$\\
Lingzhi Zhang$^{3}$\quad
Yuqian Zhou$^{3}$\quad
Eli Shechtman$^{3}$\quad
Sohrab Amirghodsi$^{3}$\quad
Xiaohang Zhan$^{3}$\\[3pt]
{\normalsize $^{1}$MIT\qquad $^{2}$CMU\qquad $^{3}$Adobe}}
\newcommand{\pdfauthors}{Yu Duan, Silong Yong, Soo Ye Kim, Yilin Wang, Zhixin Shu, Tianyu Wang, Mang Tik Chiu, Xu Ma,
Ayush Shrivastava, Ding Liu, Lingzhi Zhang, Yuqian Zhou, Eli Shechtman, Sohrab Amirghodsi, Xiaohang Zhan}
\newcommand{\acks}{We thank Anna Fr\"{u}hst\"{u}ck and David Serrano-Lozano for sharing the UniSlider code and benchmark before
their public release.}

\newcommand{\nvalUB}{227}\newcommand{\nallUB}{240}
\newcommand{\nvalGe}{181}\newcommand{\nallGe}{240}
\newcommand{\nvalGt}{188}\newcommand{\nallGt}{240}
\newcommand{\nvalDoF}{89}\newcommand{\nallDoF}{128}
\newcommand{\nvalFace}{41}\newcommand{\nallFace}{63}
\newcommand{\nvalVid}{42}\newcommand{\nallVid}{55}
\newcommand{\filteragree}{89}\newcommand{\filterkappa}{.64}\newcommand{\filtern}{966}

\newcommand{\vidAppN}{33}

\definecolor{linkblue}{rgb}{0.21,0.49,0.74}
\usepackage[pagebackref,breaklinks,colorlinks,allcolors=linkblue]{hyperref}
\hypersetup{pdftitle={SliderField: Fast Dense Sliders via Gaussian Random Fields},pdfauthor={\pdfauthors}}
\AtBeginDocument{\crefname{appendix}{App.}{Apps.}\Crefname{appendix}{Appendix}{Appendices}%
  \crefname{algorithm}{Alg.}{Algs.}\Crefname{algorithm}{Algorithm}{Algorithms}}
\title{SliderField: Fast Dense Sliders via Gaussian Random Fields}
\author{\authorblock}
\begin{document}
\maketitle
\begin{strip}
\centering
\includegraphics[width=\textwidth]{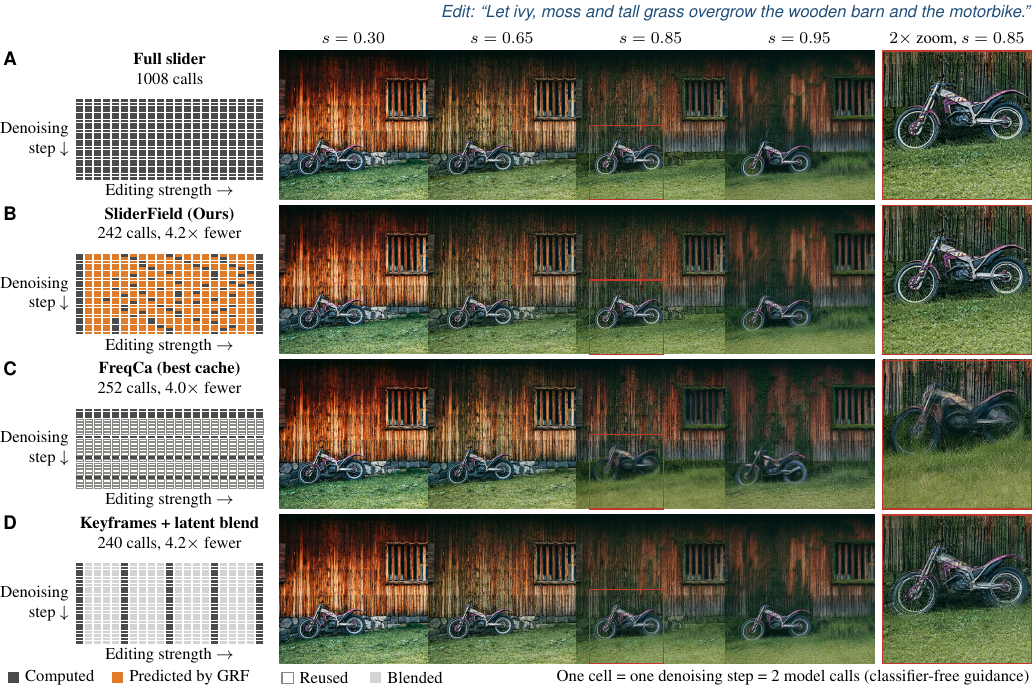}
\captionsetup{hypcap=false}
\captionof{figure}{\textbf{A slider at $4\times$ fewer model calls} (\sGt, illustrative stock photo; photo credits: App.~\ref{app:credits}).
\textbf{A}: full slider; \textbf{B}: \ours (Ours); \textbf{C}: FreqCa (best cache); \textbf{D}: keyframes + latent blend. Left: call maps; cells predicted by the
Gaussian random field (GRF) are highlighted. Right: frames and a $2\times$ zoom.
FreqCa degrades the image quality and the latent blend causes double exposures, while \ours stays close to the full slider.}
\captionsetup{hypcap=true}
\label{fig:teaser}
\end{strip}
\begin{abstract}
Dense sliders give a user fine-grained continuous control of the strength of an edit, such as the age of a face or the speed of a motion in a video.
Existing slider methods, however, render every strength as a separate generation, which makes a slider many times more expensive than a single edit.
We observe that this computation is highly redundant: the frames of a slider differ only in the strength, and the velocity predicted by the network varies smoothly along the strength as well as along the denoising steps.
Slider acceleration thus becomes a problem on a strength-by-step grid, in which one has to decide which cells to compute with the network and how to predict the rest.
We present \ours, a training-free method that answers both questions with a Gaussian random field fitted during sampling: the field predicts the velocities of the skipped cells from the computed ones, and its uncertainty determines where the network is run next.
We evaluate \ours on image and video models, on sliders with one and two attributes, and on samplers with 4 to 50 steps.
At about four to five times fewer model calls, its result stays 3.5 to 27 times closer to the fully computed slider than that of the best step-caching method at the same cost, and,
compared with simple frame interpolation between keyframes, it reduces the double exposures that appear when a slider changes geometry or content.
In a human study, participants preferred \ours over the accelerated baselines overall.
\end{abstract}
\section{Introduction}
\label{sec:intro}
A text instruction tells an editing model what to change, but not by how much~\cite{kontinuouskontext2025}. Sliders
close this gap by exposing a continuous \emph{strength}, so that a user can decide how old a face should look, how
strongly a background is blurred, or how fast a figure moves. They have been built for
concepts~\cite{gandikota2023concept}, for instruction-based image
editing~\cite{kontinuouskontext2025,slideredit2025,grag2025,unislider2026}, for depth of
field~\cite{bokehdiffusion2025} and for video~\cite{tokendial2026}. A \emph{dense} slider enables users
to scrub back and forth through many closely spaced strengths and to compare neighboring results before settling on one, giving them precise control of the generation. This line of work has concentrated on how the strength enters the model and how evenly the image
responds to it, and has left the cost of a dense slider largely unaddressed. Every method we are aware of renders
each strength as a separate generation~\cite{gandikota2023concept,gandikota2025sliderspace,baumann2025attribute,freesliders2025,flowslider2026,kontinuouskontext2025,slideredit2025,grag2025,unislider2026,bokehdiffusion2025,tokendial2026}, so a slider of $N$ frames sampled with $T$ denoising steps costs $N \times T$ model calls per guidance branch (the cells in \cref{fig:teaser}A). With current editing models this could mean minutes of computation for a single slider, which is far from the interactive experience that a slider suggests.

No existing method is designed to accelerate a slider. Two kinds of general \emph{training-free} techniques can nevertheless be applied to one, and we use both as baselines, but each of them exploits only one of the slider's two
axes, the denoising steps or the strengths. The first is step caching, which builds on the well-documented observation that a sampling trajectory is regular
along the denoising steps~\cite{chen2024trajectory,zhou2024amed,wang2025pas}: the network, or part of it, is skipped at some steps and
its cached output is reused~\cite{ma2024deepcache,teacache2025,magcache2025} or
forecast~\cite{taylorseer2025,eigencache2026} from the frame's own earlier steps (\cref{fig:teaser}C). Applied to a slider, a step cache
treats the $N$ frames as unrelated generations. The second is to sample only a few strengths in full and to fill the
frames between these keyframes afterwards, by blending in pixel or latent space (\cref{fig:teaser}D). This uses the neighboring strengths, but only after sampling, never inside the sampling process, where the frames are still being formed.

\begin{figure}[t]
\centering
\includegraphics{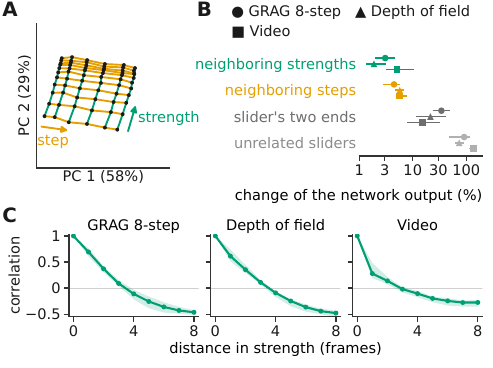}
\caption{\textbf{Slider velocities change smoothly along the strength.} \textbf{A}: velocities of one \sDoF slider (a block of 6 steps
$\times$ 11 strengths) on their top two principal components. \textbf{B}: change between two network outputs in three
settings (\sGe, \sDoF and \sVid; \cref{tab:settings}; 8 development sliders each), as their relative $L_1$ difference in
percent: neighboring strengths differ no more than neighboring steps and much less than the two ends of a slider or two
unrelated sliders. \textbf{C}: once each step's affine trend is removed, the correlation decays smoothly with the distance in strength.}
\label{fig:smooth}
\end{figure}

We hypothesize that the regularity along the steps has a counterpart along the strength.
All generations in a slider share the inputs and the noise and differ only in the strength.
We find that the output of the network, the velocity, varies smoothly along the strength just as it does along the steps: taken together, the velocities of a slider form a smooth sheet over strength and step (\cref{fig:smooth}A).
In three settings, two neighboring strengths differ by only 2--5\% in relative $L_1$, no more than two neighboring steps of the
same frame (4--6\%, the similarity that step caches rely on) and several times less than the two ends of the
slider (15--34\%; \cref{fig:smooth}B). The velocities also remain correlated across nearby strengths (\cref{fig:smooth}C), so a
skipped strength can be predicted from its neighbors much as a skipped step is predicted from the steps before it.
A dense slider therefore contains a large amount of redundancy across its frames that per-frame acceleration cannot reach, so we take the whole slider, rather than each generation, as the unit of computation. This view turns slider rendering into a problem on a grid with one cell per frame and step, in which a method has to make two decisions under a budget of model calls: which cells to compute (\textbf{placement}) and how to predict the rest (\textbf{fill}). Both decisions are free to use both axes, as well as any further axes when a slider controls several attributes.

\begin{figure}[t]
\centering
\includegraphics{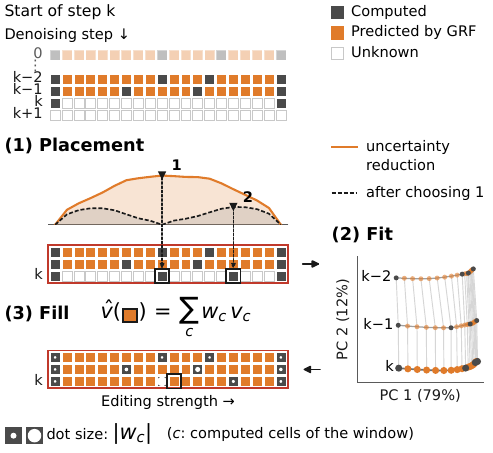}
\caption{\textbf{Illustration of \ours at denoising step $k$.}
We greedily choose frames that most reduce fill uncertainty
(\textbf{placement}; dashed: after the first choice), run the network
on them, refit the field to computed cells in steps $k{-}2,\dots,k$
(red box; \textbf{fit}), and predict skipped cells using
\cref{eq:krige} (\textbf{fill}). Simplified run on a real slider.}
\label{fig:method}
\end{figure}

Placement and fill are two sides of the same question, namely how much the computed cells tell us about a cell that
was skipped, and the smoothness of the velocities says that the answer depends mostly on how far apart the cells are
in strength and in step. A simple model that turns exactly this kind of distance-dependent correlation into both a prediction
and an uncertainty is the Gaussian random field~\cite{cressie1993statistics,rasmussen2006gpml}, and it is the basis of
\ours. \ours denoises all frames of a slider in one sampling loop and treats their velocities as a random field over
strength and step. For the fill, the velocity of a skipped cell is predicted from the cells that were computed at
nearby strengths and recent steps. For the placement, the same field tells how uncertain each prediction would be
before the network runs, so the calls of every step go where they reduce this uncertainty most (\cref{fig:method}).
The field is fitted during sampling to the slider at hand, so \ours requires no training and no additional network,
and since it only reads the outputs of the network, it does not depend on how the strength enters the model. We test \ours
on six image and video settings with different slider mechanisms and samplers, and find that at three to five times
fewer model calls it stays considerably closer to the fully computed slider than step caches with the same number of
calls, and that it shows less of the double exposure that blending between keyframes produces when a slider changes geometry or content.

In summary, our contributions are as follows.
\begin{itemize}
\item We identify the redundancy of a dense slider along its strength axis and formulate slider acceleration as two
decisions on the strength-by-step grid: which cells to compute (placement) and how to predict the rest (fill).
\item We propose \ours, a training-free method that samples all frames of a slider jointly: a Gaussian random field
fitted during sampling shares computation across strengths and steps, deciding where the network runs and predicting
every other cell.
\item We evaluate \ours on six image and video settings that cover five slider mechanisms, sliders with one and two
attributes and samplers with 4 to 50 steps, against both families of baselines at matched cost.
\end{itemize}

\section{Related work}
\label{sec:related}

\paragraph{Continuous edit sliders.} Concept Sliders~\cite{gandikota2023concept} train a low-rank adaptor per concept
and use its scale as the slider, and SliderSpace~\cite{gandikota2025sliderspace} discovers such directions without
supervision. Other methods steer text embeddings~\cite{baumann2025attribute,promptsliders2024,ekin2026steering,chiu2026textslider},
move along sparse-autoencoder directions in the text embedding~\cite{saedit2025}, or steer without
training~\cite{freesliders2025,flowslider2026}. Kontinuous Kontext~\cite{kontinuouskontext2025} maps a strength to offsets of the text
tokens' modulation parameters in FLUX.1-Kontext~\cite{flux2025kontext}. A further line of work makes the image respond evenly
to the strength or to an interpolated input~\cite{he2024aid,guo2024smooth,unislider2026}. The sliders we accelerate cover five mechanisms (\cref{tab:settings}; SliderEdit~\cite{slideredit2025},
GRAG~\cite{grag2025}, UniSlider~\cite{unislider2026}, Bokeh Diffusion~\cite{bokehdiffusion2025}, TokenDial~\cite{tokendial2026}); all render one generation
per strength, and \ours, which reads only the network's outputs, is agnostic to the mechanism.

\paragraph{Training-free acceleration.} Higher-order solvers~\cite{lu2022dpmsolver,lu2022dpmpp} and, with additional
training, distilled few-step models~\cite{song2023consistency,luo2023lcm,liu2023instaflow,sauer2023add} take fewer steps but
change the result; \ours is complementary and runs on distilled 4- and 8-step samplers in our experiments. Caching keeps the sampler and
exploits the similarity of consecutive steps of one generation: \emph{reuse} caches skip part of the network or whole
steps~\cite{ma2024deepcache,selvaraju2024fora,chen2024deltadit,zhao2024pab,zou2025toca}, \emph{adaptive} caches
decide when to skip from a cheap indicator~\cite{teacache2025,magcache2025,seacache2026,dicache2026,easycache2025,cachedit},
\emph{forecasting} caches predict the skipped output from several past steps~\cite{taylorseer2025,freqca2025,spectrum2026},
and \emph{planned} caches fix the computed steps in advance~\cite{dpcache2026,lemica2025} (mechanisms in
App.~\ref{app:cachedetails}). Among them, the most related idea comes from EigenCache~\cite{eigencache2026}, which also uses kriging (see below) and variance-based design: it estimates a temporal kernel offline from calibration prompts, chooses the computed steps by log-determinant maximization, and forecasts skipped steps from earlier steps of the same generation. These caches
work along the step axis of one generation, whereas \ours shares computation across the $N$ generations of a slider.
Computation has also been shared across generations, as early denoising steps shared by related
prompts~\cite{decatur2025reusing} (with additional fine-tuning in~\cite{sage2025}), or a stored or precomputed
trajectory of a similar generation~\cite{zhang2023redi,agarwal2024nirvana}, both fixed in advance, and GeoCache~\cite{geocache2026} caches across the views of a multi-view texture, computing a rotating
subset of views at each step and transporting their updates to the others. \ours instead selects cells by the field's
uncertainty and predicts the rest from nearby strengths and steps, with a field refitted online for every slider.

\paragraph{Kriging.} Kriging predicts a Gaussian random field at an unobserved
point as the best linear unbiased combination of the observed values~\cite{matheron1963geostatistics,cressie1993statistics,rasmussen2006gpml}: the weights follow from the covariance, so nearer
and more correlated observations count more, and the same fit gives the variance of the prediction. Universal kriging adds a
trend, and the covariance parameters are commonly fitted by restricted maximum likelihood (REML)~\cite{patterson1971reml}.
For a given covariance, the variance does not depend on the observed values, so it can also decide where to observe next, as in the design
of computer experiments~\cite{sacks1989design} and sensor placement~\cite{krause2008sensor}. \ours applies kriging to the
velocities of a slider, over strength and denoising step, and uses the same variance to decide which frames the network computes at each step.

\section{Method}
\label{sec:method}

\subsection{Problem setup}
\label{sec:problem}

A slider consists of $N$ outputs $j=0,\dots,N{-}1$, generated from the
same inputs and random seed at strengths
$\mathbf s_j\in\mathbb R^d$, with one coordinate per controlled
attribute. We call each output a \emph{frame}; for video models, a frame
is an entire clip. All evaluated sliders have $d=1$, except the
$10{\times}10$ grids of \sFace.

We consider flow-matching samplers with noise levels
$\sigma_0>\dots>\sigma_T=0$ and a network
$v=f_\theta(x,k,\mathbf s)$ predicting the velocity at step $k$.
Steps are indexed from noise to image, so $x_0$ is pure noise and $x_T$
is the output. The denoised estimate is $\hat x=x_k-\sigma_k v$.
One model call is one forward pass of $f_\theta$ (one NFE; one per
guidance branch with classifier-free guidance). The \emph{full slider}
evaluates every frame at every step; speed-up is its number of calls
divided by the method's (App.~\ref{app:calls}).

\subsection{Adaptive denoising with a random field}
\label{sec:loop}

\ours maintains one noisy latent $x_k(j)$ per frame and advances all
frames together (\cref{alg:sliderfield}). A pair $(j,k)$ is a
\emph{cell}. At each step $k$, \ours (1) selects frames for network
evaluation, (2) refits a Gaussian random field to computed velocities
in a recent temporal window, and (3) predicts the remaining velocities.
Placement uses the field fitted through step $k{-}1$; fitting and
filling also use the current step's evaluations. The sampler update
is unchanged.

\paragraph{(1) Placement.}
Let $\mathcal O_{<k}$ be the previously computed cells in the temporal
window. For a candidate set $C$ of frames to evaluate at step $k$,
let $\eta^2 V_j(C)$ be the posterior variance of the predicted velocity
at $(j,k)$, conditioned on $\mathcal O_{<k}$ and the hypothetical
observations $\{(i,k):i\in C\}$. Since this variance depends only on
observation locations, frames can be selected before network evaluation.

We minimize the weighted total posterior variance
\begin{equation}
U(C)=\sum_{j\notin C}\gamma_j V_j(C),
\end{equation}
where $\gamma_j$ up-weights regions with larger leave-one-out
prediction errors (App.~\ref{app:method}). Starting from the strength
domain's corners (the two endpoints for $d=1$), which are always
computed, \ours greedily adds the frame that most reduces uncertainty:
\begin{equation}
C \leftarrow C \cup
\big\{\arg\min_{j\notin C} U(C\cup\{j\})\big\}.
\label{eq:eer}
\end{equation}
We update the variances after each selection until $|C| = B_k$, including the corners. At the first step, with no previous observations, the default kernel makes this selection
approximately uniform. The network is then evaluated on $C_k{=}C$.

\paragraph{(2) Fit.}
We fit the field to computed velocities in steps $k{-}W,\dots,k$,
at warped strength coordinates
$\mathbf u\in[0,1]^d$ and temporal coordinates
$\tau\in\{\max(0,k-W),\dots,k\}$. Each latent element $m$ of the
velocity is modeled as a Gaussian random field with its own
step-dependent affine trend:
\begin{equation}
X_m(\mathbf u,\tau)
=
\beta_{0,\tau}^{(m)}
+
\big(\boldsymbol\beta_{1,\tau}^{(m)}\big)^\top\mathbf u
+
Z_m(\mathbf u,\tau).
\end{equation}
Although latent elements have different values and trends, their
residuals share a covariance function, allowing the same kriging
weights for every element. The per-step affine trend captures
strength-dependent mean variation, while the zero-mean residual
has separable covariance:
\begin{equation}
\begin{split}
&\mathrm{Cov}\big(
Z_m(\mathbf u,\tau),Z_m(\mathbf u',\tau')
\big)\\
&=\eta^2\left[
\prod_{a=1}^{d}
\rho_s(|u_a-u'_a|;\ell_a)
\,\rho_t(|\tau-\tau'|;\ell_t)
+\nu\delta
\right],
\end{split}
\label{eq:cov}
\end{equation}
where $\rho_s$ is a kernel along each strength axis, $\rho_t$ is an
exponential kernel along denoising steps, and $\nu$ is a nugget
relative to the sill $\eta^2$; $\delta$ is one for the same cell and
zero otherwise (\cref{fig:smooth}C).

Uniform strength intervals need not correspond to uniform changes
in output. We therefore warp each strength axis using $L_2$ distances
between neighboring denoised estimates at the previous step, forming
a normalized cumulative arc-length coordinate $u_a\in[0,1]$.
For multi-dimensional grids, distances are averaged over grid lines
parallel to each axis. Larger changes thus receive more resolution
in the warped coordinate; initial coordinates are uniform. We refit
the kernel family, length scales $\ell_a,\ell_t$ and nugget at every step by
REML, using only inner products of
the observed velocities (App.~\ref{app:method}).

\paragraph{(3) Fill.}
Let $\mathcal O_k$ be all computed cells in the temporal window,
including those evaluated at step $k$. For each frame $j$ not
evaluated at the current step, we predict its velocity by
\begin{equation}
\hat v(j,k)=
\sum_{c\in\mathcal O_k}w_{jc}\,v(c).
\label{eq:krige}
\end{equation}
The universal-kriging weights $w_{jc}$ are determined by the fitted
covariance and trend. They reproduce the affine trend exactly,
minimize the posterior variance and follow from a linear system
involving covariances among observations and with the target cell
(App.~\ref{app:method}). The predicted velocity is applied to frame $j$'s own
noisy latent $x_k(j)$.

\paragraph{Configuration and cost.}
We use the same flat per-step budget ($B_k$ equal up to rounding) and
window $W=2$ across all models and samplers, fixed on development
sliders (\cref{tab:constants}). Covariance hyperparameters are fitted
per slider by REML; alternatives are evaluated in
\cref{sec:ablations}.

The kriging system has at most $(W+1)\max_k B_k$ observations,
independent of latent resolution; the high-dimensional velocities
enter through pairwise inner products. End to end on one A100,
\ours is $3.3$--$4.8\times$ faster than the full slider in five
settings at the speed-ups of \cref{tab:main}, and $2.4\times$ faster on \sUB,
where model calls are short. It uses at most $0.5$\,GB more GPU
memory at these speed-ups (App.~\ref{app:walltime}).

\section{Experiments}
\label{sec:experiments}
\subsection{Setup}
\label{sec:setup}
\begin{table}[hbt]
\centering
\scriptsize
\setlength{\tabcolsep}{1.2pt}
\caption{\textbf{Evaluation settings}: short name, model and slider method, sampling steps
$\times$ model calls per step, frames $N$ and test sliders (all / valid). Lightn.: Lightning distillation.}
\label{tab:settings}
\begin{tabular}{@{}lllcr@{}}
\toprule
Name & Model + slider method & Steps & $N$ & Test \\
\midrule
GRAG 8-step & Qwen-Image-Edit + GRAG~\cite{grag2025}, Lightn. & $8{\times}1$ & 21 & 240 / 181 \\
GRAG 24-step & Qwen-Image-Edit + GRAG & $24{\times}2$ & 21 & 240 / 188 \\
UniSlider 4-step & FLUX.2-klein 4B + UniSlider~\cite{unislider2026} & $4{\times}1$ & 21 & 240 / 227 \\
Depth of field & FLUX.1-dev + Bokeh Diffusion~\cite{bokehdiffusion2025} & $30{\times}1$ & 20 & 128 / 89 \\
Faces & FLUX.1-Kontext + SliderEdit~\cite{slideredit2025} & $12{\times}1$ & $10{\times}10$ & 63 / 41 \\
Video & Wan2.1-1.3B + TokenDial~\cite{tokendial2026} & $50{\times}3$ & 20 & 55 / 42 \\
\bottomrule
\end{tabular}
\end{table}

\begin{figure*}[hbt]
\centering
\includegraphics{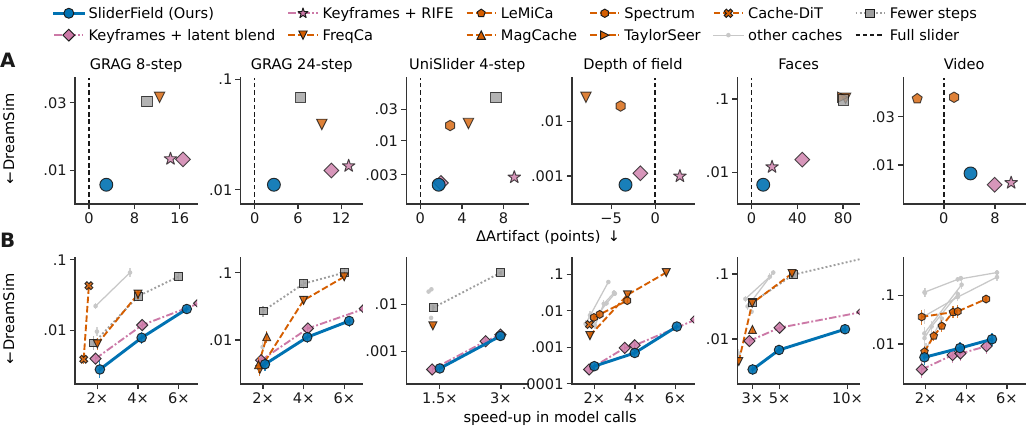}  %
\caption{\textbf{Fidelity, artifacts and speed-up.} \textbf{A}:~At the main speed-up of each setting (rows of \cref{tab:main}): mean
DreamSim to the full slider against $\Delta$Artifact, the artifact rate minus the full slider's. \textbf{B}:~Mean DreamSim against the speed-up in model calls, every configuration at its measured speed-up (bars: 95\%
slider-bootstrap intervals; gray: other caches; App.~\ref{app:baselines}). Fewer steps on
\sDoF (DreamSim $>.12$) is omitted in both.}
\label{fig:speedup}
\end{figure*}

\paragraph{Settings.} We evaluate on six settings that cover five slider mechanisms (\cref{tab:settings},
App.~\ref{app:settings}). Each setting is evaluated at two or three speed-ups, and we refer to the one reported in
\cref{tab:main} as its \emph{main speed-up}. We report results on the \emph{valid} test sliders, for which a VLM judges the full slider to make the intended change without generation failures (App.~\ref{app:valid}).

\paragraph{Baselines.} We compare with the two families of training-free acceleration.
\emph{Per-frame acceleration} treats the $N$ frames as separate generations: we evaluate eleven step-caching methods using their official code (or ports where a release does not support the model), with three to nine applicable methods per setting, tuned within their documented ranges on development sliders, as well as sampling with fewer
steps (App.~\ref{app:baselines}). \emph{Keyframe interpolation} computes a few evenly spaced strengths in full and, after sampling, fills
the frames between them from the neighboring keyframes alone, by a latent blend or the pretrained
interpolator RIFE~\cite{huang2022rife}. All baselines are matched to \ours in model calls, using at most 15\% more; configurations outside this budget or
their method's documented range are marked and not ranked (App.~\ref{app:legend}).

\paragraph{Metrics.} We use two families of metrics. \emph{Reference-based} metrics measure how closely a method
reproduces the full slider, which is the goal of acceleration: the DreamSim distance~\cite{fu2023dreamsim} between each
frame and the full slider's frame at the same strength, averaged over frames and sliders, its value at the worst frame of each slider,
and PSNR. A frame can be close to the reference on average and still show a visible defect, such as a double exposure
where two strengths are mixed, so we add \emph{reference-free} measures. A VLM judge (Gemini 3.1 Pro; \mbox{Qwen3-VL-30B} on \sDoF) flags frames with
such mixing artifacts; it is validated against human labels on 550 frames, with an overall AUC of .76 (\cref{tab:judgeval};
human labels on \sFace: App.~\ref{app:facelabels}). It judges the same frames for every method, half of them at the full slider's sharpest
transitions, and we report the artifact rate minus the full slider's in percentage points ($\Delta$Artifact). Gemini also
rates perceptual quality (PQ) on a 0--10 scale~\cite{ku2024viescore}; further measures are in
App.~\ref{app:metrics}.

\subsection{Main results}
\label{sec:results}

\begin{figure*}[t]
\centering
\includegraphics{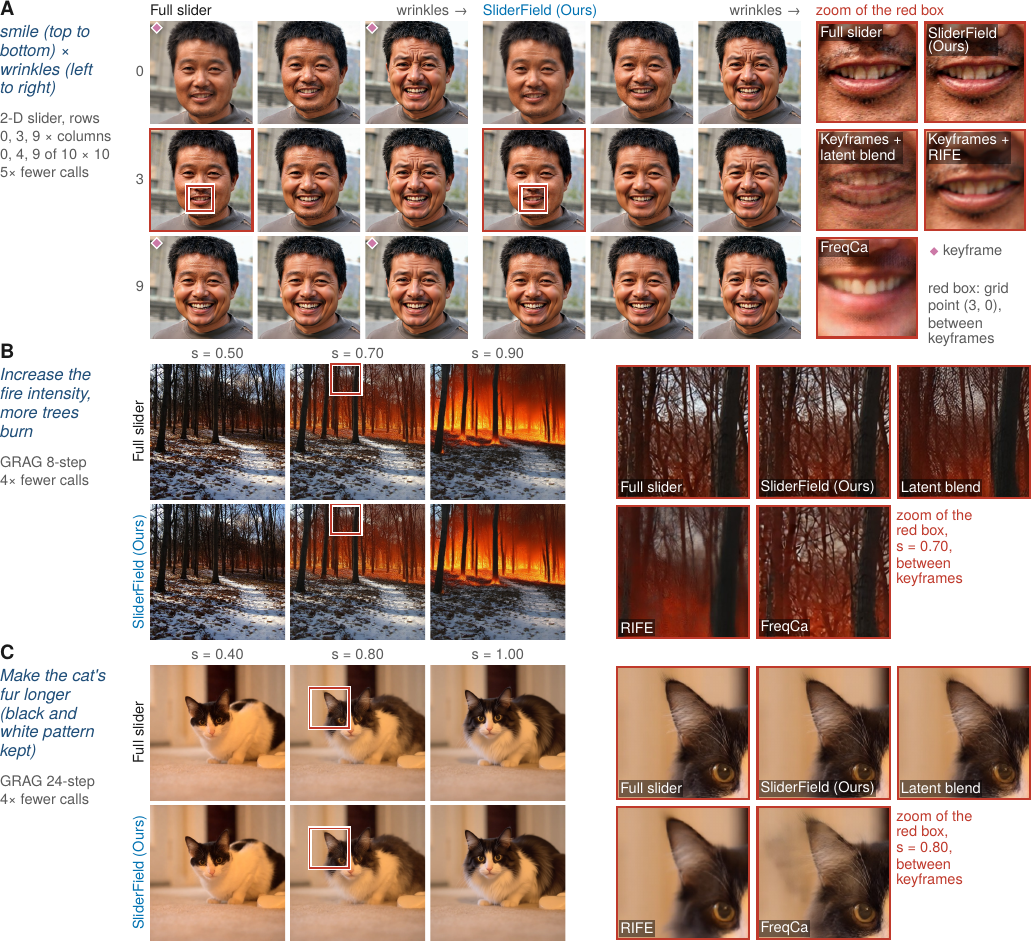}
\caption{\textbf{Sliders at $4$--$5\times$ fewer model calls.} \textbf{A}:~Smile $\times$ wrinkles on a real photograph ($5\times$; $3{\times}3$ of the $10{\times}10$ grid): the latent blend doubles the mouth, RIFE blurs it and FreqCa smooths the skin. \textbf{B},~\textbf{C}: test sliders on \sGe
and \sGt ($4\times$): the full slider and \ours at three strengths, and right, all methods at the middle strength, which
lies between two keyframes. The latent blend superimposes bare branches on the burning canopy and doubles the cat's ear,
RIFE smears the trunk and softens the fur, and FreqCa adds a see-through patch. \ours stays close to the full
slider throughout. Zooms: the red box at native resolution. Photo credits: App.~\ref{app:credits}.}
\label{fig:strips}
\end{figure*}

\begin{table*}[hbt]
\centering
\scriptsize
\setlength{\tabcolsep}{5pt}
\renewcommand{\arraystretch}{0.92}
\caption{\textbf{Results at the main speed-up of each setting} (nominal; measured: \cref{fig:speedup}B). Methods use at most 15\% more model calls than ours;
$^{\dagger}$: beyond the method's documented range, $^{\S}$: more than 15\% more calls; such rows, like the full slider, are not ranked.
Wall: the full slider's time over the method's (App.~\ref{app:timing}). DS, Worst: mean / worst-frame DreamSim to the full slider. $\Delta$Artif.: artifact
rate minus the full slider's (points). PQ: perceptual quality (0--10). KF: keyframes; blend: latent blend. Other marks: App.~\ref{app:legend}; all
columns: \cref{tab:main-full}.}
\label{tab:main}
\begin{tabular}[t]{@{}lr|ccc|cc@{}}
\toprule
Method & Wall$\uparrow$ & DS$\downarrow$ & Worst$\downarrow$ & PSNR$\uparrow$ & $\Delta$Artif.$\downarrow$ & PQ$\uparrow$ \\
\rowsinput tables/rows_main_short_a.tex
\bottomrule
\end{tabular}\hfill
\begin{tabular}[t]{@{}lr|ccc|cc@{}}
\toprule
Method & Wall$\uparrow$ & DS$\downarrow$ & Worst$\downarrow$ & PSNR$\uparrow$ & $\Delta$Artif.$\downarrow$ & PQ$\uparrow$ \\
\rowsinput tables/rows_main_short_b.tex
\bottomrule
\end{tabular}
\end{table*}

\Cref{fig:speedup}A summarizes the comparison at the main speed-up of each setting.
\ours lies on the lower-left Pareto frontier in all six settings: it is the only
method there on \sGe, \sGt, \sUB and \sFace, and shares it with Spectrum~\cite{spectrum2026} and
FreqCa~\cite{freqca2025} on \sDoF and with LeMiCa~\cite{lemica2025} and the latent blend on \sVid.
Its advantage is smallest on \sVid, where sliders change evenly across
strength, favoring interpolation, and the 50-step sampler offers caches
many similar steps to skip.

\paragraph{Per-frame acceleration drifts from the full slider.} At the same number of model calls, the best step cache has \mbox{3.5--27}$\times$ the DreamSim distance of \ours in the five settings in which a cache reaches the main
speed-up (\cref{tab:main}). On \sUB, a 4-step distilled model, no cache reaches it within its documented range, and
taking fewer steps changes the result far more than \ours does. The drift is visible as a loss of detail and quality:
FreqCa smooths the skin in \cref{fig:strips}A, and on \sFace the caches and fewer steps lose about 2.5 points of PQ. At the main speed-ups the advantage of \ours holds for the worst frame of a slider as well as for the
average, and it grows with the speed-up (\cref{fig:speedup}B), since a cache has only a frame's own trajectory to draw on,
whereas \ours can always use the neighboring strengths. On \sFace, \ours at $10\times$ is as close to the full slider
as the best cache at $3\times$.

\paragraph{Keyframe interpolation produces mixing artifacts.} Filling the frames between keyframes after sampling is
cheap, but it fails exactly where a slider is interesting: when the content changes between two keyframes, a blended
frame superimposes them, with double edges and see-through objects (\cref{fig:teaser}D, \cref{fig:strips}), and RIFE
produces blurred mixtures. The judge flags the latent blend and RIFE at least as often as \ours in every setting and far more often on \sGe, \sGt and \sFace, and the excess of the blend is concentrated in the keyframe intervals in which the full slider moves most (\cref{tab:kf-where}).
The artifact rate of \ours remains within 4.2 points of the full slider in five settings and 10.2 points on \sFace.
\ours also has the lowest worst-frame DreamSim (tied on \sVid) and a higher PQ than
both keyframe methods in all six settings. Its mean DreamSim is lower in all settings but \sVid (App.~\ref{app:tables}).

\begin{table}[hbt]
\centering
\scriptsize
\setlength{\tabcolsep}{2pt}
\caption{\textbf{Human study} (15 raters): net preference for \ours against each method in smoothness, artifacts and overall (positive: \ours preferred).
Images: \sGe, \sUB and \sFace. Protocol: App.~\ref{app:studyprotocol}.}
\label{tab:study}
\begin{tabular}{@{}lcccccc@{}}
\toprule
& \multicolumn{3}{c}{Images} & \multicolumn{3}{c}{\sVid} \\
\cmidrule(lr){2-4}\cmidrule(l){5-7}
\oursrow{} against & Smooth. & Artif. & Overall & Smooth. & Artif. & Overall \\
\rowsinput tables/rows_study_main.tex
\bottomrule
\end{tabular}
\end{table}

\paragraph{Image quality.} \ours keeps the image quality of the full slider: in all five image settings its PQ
is at most 0.06 and its LIQE score~\cite{zhang2023liqe} at most 0.09 below the
full slider's, and on \sVid its VBench~\cite{vbench} quality score is within 0.15 points (\cref{tab:main}, App.~\ref{app:vq}).

\paragraph{Human study.} Fifteen raters provided 383 pairwise judgments, comparing \ours against another method side by side without knowing the method identities (\cref{tab:study}, App.~\ref{app:studyprotocol}). On the three image settings of the study, raters preferred
\ours overall to every accelerated baseline and saw fewer artifacts in it than in each of them, while the full slider
was still preferred on artifacts and overall. On \sVid, the full slider often redraws content that is unrelated to the
attribute from one strength to the next, which \ours and the keyframe methods largely avoid (\cref{fig:vc}, App.~\ref{app:vc}); raters
preferred \ours to the full slider and to the caches there, and rated it on par with the keyframe methods.

\subsection{Ablations and analysis}
\label{sec:ablations}

\begin{table}[hbt]
\centering
\scriptsize
\setlength{\tabcolsep}{1.7pt}
\caption{\textbf{Ablations} at matched model calls. DS: DreamSim to the full slider ($\times10^{3}$); $\Delta$Artif.:
artifact rate minus \ours's (points). Marks: App.~\ref{app:legend}; all settings: \cref{tab:ablation-full}.}
\label{tab:ablation}
\begin{tabular}{@{}lcc@{\hspace{5pt}}cc@{\hspace{5pt}}cc@{}}
\toprule
& \multicolumn{2}{c}{\sGe, $4\times$} & \multicolumn{2}{c}{\sFace, $5\times$} & \multicolumn{2}{c}{\sVid, $4\times$} \\
\cmidrule(lr){2-3}\cmidrule(lr){4-5}\cmidrule(l){6-7}
Variant & DS$\downarrow$ & $\Delta$Artif.$\downarrow$ & DS$\downarrow$ & $\Delta$Artif.$\downarrow$ & DS$\downarrow$ & $\Delta$Artif.$\downarrow$ \\
\midrule
\rowsinput tables/rows_ablation.tex
\bottomrule
\end{tabular}
\end{table}

\paragraph{Ablations.} We change one component of \ours at a time at
matched model calls (\cref{tab:ablation}), varying the placement, fill and
field components. \emph{Uniform} placement, which evaluates the same
evenly spaced strengths at every step, increases DreamSim by about half
on \sGe and more than doubles it on \sFace; \emph{rotation}, which shifts
the placement pattern across steps as in GeoCache~\cite{geocache2026}, is also worse in all three settings.
For the fill, replacing kriging with \emph{linear} interpolation in $u$ of the
nearest computed frames' denoised estimates raises DreamSim from 7.9 to 12.5 on \sGe
and from 6.8 to 21.3 on \sFace (DreamSim $\times10^3$), and increases
the artifact rate on \sFace. Copying the \emph{nearest} computed frame
is worse still in DreamSim, although it rarely triggers the artifact
judge because the resulting frames remain individually clean.
Removing previous-step observations ($W{=}0$) degrades all three
settings, while the warped strength coordinate is most helpful on
image settings, where changes can be concentrated in narrow strength
intervals.

\paragraph{Alternative designs.} \ours uses the same configuration
(flat budget, $W{=}2$) across all six settings, and none of the more
elaborate alternatives is significantly better in every setting
(\cref{tab:alt}). A kernel fixed per setting using development sliders
instead of the online REML fit shows mixed results; the online fit avoids this per-setting tuning. Other alternatives, such as a per-region field, an early-step-heavy
budget and fitting the field to denoised estimates, give small or
setting-specific gains, and a spline fill is worse (App.~\ref{app:reverse}).

\begin{figure}[bt]
\centering
\includegraphics{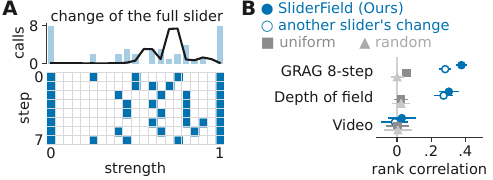}
\caption{\textbf{\ours computes a frame more often where the full slider changes.} \textbf{A}: model calls of a \sGe test slider at $4\times$ (filled: computed), calls per frame (bars) and the full slider's
local change (line). \textbf{B}: rank correlation between a frame's calls and its local change at $4\times$ (95\% intervals)
for \ours, uniform and random placement, and \ours against another slider's change.}
\label{fig:placement}
\end{figure}

\paragraph{Analysis.} \emph{Placement.} On the 1-D image settings, \ours allocates more calls to
frames where the full slider changes faster (\cref{fig:placement}, App.~\ref{app:callmaps}).
Although the full slider is not available to the method, its allocation
on \sGe recovers 88\% of the improvement that an oracle placement,
which has access to the full slider, achieves over uniform placement
(App.~\ref{app:reverse}).
\emph{Slider density.} With more frames between the same endpoints,
neighboring frames become more alike, allowing more computation to be
shared. On \sGe, the largest speed-up at which \ours keeps a mean
DreamSim of at most .01 on interior frames grows to $16.5\times$ at 81
frames, compared with $13.3\times$ for keyframe latent blending, whereas
caches and fewer steps gain nothing from a denser slider
(App.~\ref{app:densitymore}).
\section{Discussion}
\label{sec:conclusion}

\ours renders a dense slider as a joint sampling problem on a strength-by-step grid, using a Gaussian random field to decide which cells the network computes and to predict the rest. With a shared configuration across all six settings, it stays substantially closer to the full slider than step caches with matched budgets at the main speed-ups, while reducing mixing artifacts compared with keyframe blending, particularly around sharp content transitions. More broadly, our work suggests a general direction for accelerating generative models: identifying shared structure across related generations, predicting uncomputed model evaluations together with their uncertainty, and using this uncertainty to allocate computation. Extending this approach beyond sliders, for example to groups of related video generations or prompt-conditioned generations, is an interesting direction for future work.

\paragraph{Limitations.}
Some limitations arise from the prediction model: SliderField predicts skipped velocities as linear combinations of computed ones and does not model motion or discrete content changes. Consequently, at abrupt changes of content, a predicted frame can still mix two states, and large motions may require a motion-aware fill, such as a latent interpolator trained for this purpose and applied inside sampling. Another limitation arises from the system design: because all frames are denoised jointly, the first frame becomes available only near the completion of the entire slider (App.~\ref{app:walltime}), which rules out progressive previews.
\ifdefempty{\acks}{}{\section*{Acknowledgments}\acks}
\FloatBarrier
\section*{LLM Usage Statement}
LLM-based coding assistants and agents (Claude models by Anthropic, used through Claude Code) were used extensively throughout this work under the authors' direction: to search for related work, to discuss experiment designs, to write and run experiment, evaluation and plotting code and the human-study web page, to edit the text of all sections and the figures, and to critique drafts.
The vision-language models Gemini 3.1 Pro and \mbox{Qwen3-VL-30B} served as automatic judges, Gemini 3.1 Pro selected the valid test sliders (with Claude Opus 5.5 in a robustness check of this selection), and \mbox{Qwen3-VL-8B} checked the probe renders of the face grids, as described in \cref{sec:setup} and the appendix. The image and video models whose sliders we accelerate are themselves generative models; every generated image and video in the paper is their output, from credited photographs or benchmark inputs. The authors checked all code, results and text and take full
responsibility for the content of the paper.

{
    \small
    \bibliographystyle{ieeenat_fullname}
    \bibliography{refs}
}
\clearpage
\appendix
\crefalias{section}{appendix}\crefalias{subsection}{appendix}
\section*{Appendix}
\Cref{app:method} gives the full algorithm of \ours, the fit of the random field, the fill, the
placement and the hyperparameters. \Cref{app:setup} describes the experimental
setup, \cref{app:results} reports the complete results, \cref{app:analyses} gives additional analyses, and \cref{app:qual}
shows qualitative results, including sliders with three attributes.

\section{Method details}
\label{app:method}
This section states \ours in equations. After the notation and the full sampling loop (\cref{alg:sliderfield}), it
defines the random field and derives its kriging predictor, and then follows the lines of \cref{alg:sliderfield} in
order: the strength coordinates, the placement, the fit, the fill and the placement weights, followed by the per-step
budgets and the options evaluated in \cref{app:reverse}. Eqs.~(1)--(5) are those of \cref{sec:method}, and
\cref{tab:constants} lists the fixed hyperparameters.

\paragraph{Notation.} As in \cref{sec:method}, a slider has $N$ \emph{frames} $j=0,\dots,N{-}1$,
generated from the same inputs and initial noise $\varepsilon$ at strengths $\mathbf s_j\in\mathbb R^d$. All sliders of
the six settings have $d=1$ except the $10{\times}10$ grids of \sFace ($d=2$); for a video model, a frame is a whole clip. A
flow-matching sampler with noise levels $\sigma_0>\dots>\sigma_T=0$ runs the steps $k=0,\dots,T{-}1$; $x_k(j)$ is the
noisy latent of frame $j$ before step $k$, so $x_0(j)=\varepsilon$ and $x_T(j)$ is the output. A \emph{model call} is
one forward pass of the network $f_\theta$, one per guidance branch with classifier-free guidance; the \emph{full
slider} runs the network on every frame at every step, and the \emph{speed-up} of a method is the number of model calls
of the full slider divided by that of the method.

A \emph{cell} $c=(j,k)$ is a frame at a step. A \emph{computed} cell has the velocity
$v(c)=f_\theta(x_k(j),k,\mathbf s_j)$; every other cell is \emph{filled} with a predicted velocity $\hat v(c)$. In both
cases the denoised estimate of the cell is $\hat x(c)=x_k(j)-\sigma_kv(c)$, with $\hat v(c)$ in place of $v(c)$ for a
filled cell. $C_k$ is the set of frames computed at step $k$ and $B_k=|C_k|$ its \emph{budget}; $C_k$ always contains
the $2^d$ \emph{corners} of the strength domain (the two endpoints when $d=1$). The \emph{window} of step $k$ holds the
steps $\max(0,k{-}W),\dots,k$. $\mathcal O_{<k}$ denotes the computed cells of the window before step $k$,
$\mathcal O_k=\mathcal O_{<k}\cup\{(i,k):i\in C_k\}$, and $n=|\mathcal O_k|$. Each velocity has $M$ latent elements,
indexed by $m$.

\begin{algorithm}[!ht]
\caption{\ours: joint denoising of a slider}
\label{alg:sliderfield}
\begin{algorithmic}[1]
\Require network $f_\theta$; strengths $\mathbf s_0,\dots,\mathbf s_{N-1}$; noise $\varepsilon$; budgets
$B_0,\dots,B_{T-1}$; window $W$
\State $x_0(j)\gets\varepsilon$, $\gamma_j\gets1$ for all $j$; $\phi\gets\phi_0$\label{alg:l-init}
\For{$k=0,\dots,T-1$}
  \State $\mathbf u\gets$ coordinates from $\hat x(\cdot,k{-}1)$\Comment{\eqref{eq:a-warp}}\label{alg:l-warp}
  \State $C_k\gets$ corners $+$ greedy frames\Comment{(1), (2)}\label{alg:l-place}
  \State $v(j,k)\gets f_\theta(x_k(j),k,\mathbf s_j)$, $j\in C_k$\label{alg:l-compute}
  \State rescale $\mathbf u$ on $C_k$\Comment{\eqref{eq:a-rescale}}\label{alg:l-rescale}
  \State $\phi\gets$ REML fit on $\mathcal O_k$\Comment{\eqref{eq:a-reml}}\label{alg:l-fit}
  \State $v(j,k)\gets\hat v(j,k)$, $j\notin C_k$\Comment{(5)}\label{alg:l-fill}
  \State update $\gamma$ on $C_k$\Comment{\eqref{eq:a-gamma}}\label{alg:l-gamma}
  \State $x_{k+1}(j)\gets x_k(j)+(\sigma_{k+1}{-}\sigma_k)\,v(j,k)$, all $j$\label{alg:l-step}
\EndFor
\State \Return decoded frames $x_T(0),\dots,x_T(N{-}1)$
\end{algorithmic}
\end{algorithm}

\begin{table}[t]
\centering
\small
\setlength{\tabcolsep}{4pt}
\caption{\textbf{Fixed hyperparameters of \ours}, set on development sliders and the same in all six settings, which
also share the flat budget of \cref{eq:a-budget}. The covariance hyperparameters (the kernel family, the length scales
and the nugget) are not among them: REML fits them at every step, over the whole grid of \cref{eq:a-grid} every $R$
steps and by a local search in between; $\phi_0$ is used only before the first fit and when too few cells are computed
to fit.}
\label{tab:constants}
\begin{tabular}{@{}lc@{}}
\toprule
Hyperparameter & Value \\
\midrule
Window $W$ (steps before the current one) & 2 \\
Steps $R$ between searches of the whole grid & 6 \\
Initial kernel $\phi_0$: family & Mat\'ern-3/2 \\
\phantom{Initial kernel $\phi_0$:} $\ell_a$, $\ell_t$, $\nu$ & 0.3, 3, 0.01 \\
Smoothing width $b$ of $\gamma$ & 2 frames$^{*}$ \\
Clip range $[\gamma_{\min},\gamma_{\max}]$ & $[0.1,10]$ \\
Update rate $\alpha$ of $\gamma$ & 1/2 \\
\bottomrule
\multicolumn{2}{@{}l@{}}{\footnotesize $^{*}$1 grid unit on the 2-D grids of \sFace.}
\end{tabular}
\end{table}

\paragraph{The random field.} The field models the velocities of the computed cells $c_1,\dots,c_n$ of $\mathcal O_k$.
Each cell $c$ has a step $\tau_c$ and warped strength coordinates $\mathbf u_c\in[0,1]^d$; a cell of an earlier step
of the window takes its frame's coordinates of the current step. Collecting latent element $m$ of the computed
velocities in $\mathbf y_m=(v_m(c_1),\dots,v_m(c_n))^\top$, the model of Eqs.~(3) and (4) reads
\begin{equation}
\mathbf y_m=\mathbf F\boldsymbol\beta^{(m)}+\mathbf z_m,\qquad
\mathbf z_m\sim\mathcal N(\mathbf 0,\eta^2\boldsymbol\Sigma),
\label{eq:a-model}
\end{equation}
for $m=1,\dots,M$. The trend matrix $\mathbf F\in\mathbb R^{n\times p}$ has $d{+}1$ columns for each step $\tau$ of
the window, $\mathbf 1[\tau_c{=}\tau]$ and $\mathbf 1[\tau_c{=}\tau]\,u_{c,a}$ for $a=1,\dots,d$, so that
$\boldsymbol\beta^{(m)}\in\mathbb R^p$ stacks the intercepts $\beta^{(m)}_{0,\tau}$ and slopes
$\boldsymbol\beta^{(m)}_{1,\tau}$ of Eq.~(3); columns of steps without computed cells are dropped. Every element has
its own trend coefficients, while all elements share the covariance matrix
\begin{equation}
\begin{gathered}
\Sigma_{cc'}=\rho(c,c')+\nu\,\delta_{cc'},\\
\rho(c,c')=\rho_t(|\tau_c{-}\tau_{c'}|;\ell_t)\textstyle\prod_{a=1}^{d}\rho_s(|u_{c,a}{-}u_{c',a}|;\ell_a),
\end{gathered}
\label{eq:a-sigma}
\end{equation}
which is Eq.~(4) at unit sill. With a distance $h\ge0$ and a length scale $\ell$, the step kernel and the three
families of the strength kernel are
\begin{equation}
\begin{gathered}
\rho_t(h;\ell)=e^{-h/\ell},\\
\rho_s(h;\ell)\in\bigl\{e^{-h/\ell},\ \bigl(1{+}\tfrac{\sqrt3h}{\ell}\bigr)e^{-\sqrt3h/\ell},\ e^{-h^2/(2\ell^2)}\bigr\},
\end{gathered}
\label{eq:a-kernels}
\end{equation}
the exponential, Mat\'ern-3/2 and squared-exponential kernels~\cite{rasmussen2006gpml}, which range from rough to very
smooth; one family is used for all strength axes. The covariance hyperparameters of the field are
$\phi=(\rho_s,\ell_1,\dots,\ell_d,\ell_t,\nu)$, and the sill $\eta^2$ sets its scale. The observed velocity $v(c)$ is
the one the sampler uses, \ie after the guidance branches are combined, flattened over the latent of the generated
image or video; tokens of an editing model's conditioning image are excluded. Only computed cells are observations;
filled velocities are never fed back into the field.

\paragraph{Kriging.} Let $c_*=(j,k)$ be a cell to predict, $\boldsymbol\kappa_*=(\rho(c_*,c_i))_{i=1}^n$ its
correlations with the computed cells, $\kappa_{**}=1+\nu$ its variance at unit sill (nugget included), and
$\mathbf f_*\in\mathbb R^p$ its row of the trend matrix. If $\boldsymbol\beta^{(m)}$ were known, the conditional
distribution of a jointly Gaussian vector would give the prediction
$\mathbf f_*^\top\boldsymbol\beta^{(m)}+\boldsymbol\kappa_*^\top\boldsymbol\Sigma^{-1}(\mathbf y_m-\mathbf F\boldsymbol\beta^{(m)})$
with variance $\eta^2(\kappa_{**}-\boldsymbol\kappa_*^\top\boldsymbol\Sigma^{-1}\boldsymbol\kappa_*)$. Universal
kriging~\cite{cressie1993statistics} does not assume a known trend. It takes the linear predictor
$\mathbf w_*^\top\mathbf y_m$ that is unbiased for every $\boldsymbol\beta^{(m)}$, \ie
$\mathbf F^\top\mathbf w_*=\mathbf f_*$, and has the smallest error variance
$\eta^2(\mathbf w_*^\top\boldsymbol\Sigma\mathbf w_*-2\mathbf w_*^\top\boldsymbol\kappa_*+\kappa_{**})$. Setting the
gradient of the Lagrangian
$\mathbf w^\top\boldsymbol\Sigma\mathbf w-2\mathbf w^\top\boldsymbol\kappa_*+2\boldsymbol\lambda^\top(\mathbf F^\top\mathbf w-\mathbf f_*)$
to zero gives the linear system
\begin{equation}
\begin{bmatrix}\boldsymbol\Sigma&\mathbf F\\ \mathbf F^\top&\mathbf 0\end{bmatrix}
\begin{bmatrix}\mathbf w_*\\ \boldsymbol\lambda_*\end{bmatrix}
=\begin{bmatrix}\boldsymbol\kappa_*\\ \mathbf f_*\end{bmatrix}
\label{eq:a-uk}
\end{equation}
with Lagrange multipliers $\boldsymbol\lambda_*\in\mathbb R^p$, and, after substituting
$\boldsymbol\Sigma\mathbf w_*=\boldsymbol\kappa_*-\mathbf F\boldsymbol\lambda_*$, the error variance
$\eta^2V_*$ with
\begin{equation}
V_*=\kappa_{**}-\mathbf w_*^\top\boldsymbol\kappa_*-\boldsymbol\lambda_*^\top\mathbf f_*.
\label{eq:a-var}
\end{equation}
With $\mathbf H=\mathbf F^\top\boldsymbol\Sigma^{-1}\mathbf F$, block elimination solves \eqref{eq:a-uk} as
\begin{equation}
\mathbf w_*=\boldsymbol\Sigma^{-1}\bigl(\boldsymbol\kappa_*+\mathbf F\mathbf H^{-1}\mathbf r_*\bigr),\quad
\mathbf r_*=\mathbf f_*-\mathbf F^\top\boldsymbol\Sigma^{-1}\boldsymbol\kappa_*,
\label{eq:a-ukw}
\end{equation}
and $\boldsymbol\lambda_*=-\mathbf H^{-1}\mathbf r_*$, which shows how kriging relates to the known-trend case. The predictor is the conditional mean above with
$\boldsymbol\beta^{(m)}$ replaced by its generalized-least-squares estimate
$\hat{\boldsymbol\beta}^{(m)}=\mathbf H^{-1}\mathbf F^\top\boldsymbol\Sigma^{-1}\mathbf y_m$,
\begin{equation}
\mathbf w_*^\top\mathbf y_m=\mathbf f_*^\top\hat{\boldsymbol\beta}^{(m)}
+\boldsymbol\kappa_*^\top\boldsymbol\Sigma^{-1}\bigl(\mathbf y_m-\mathbf F\hat{\boldsymbol\beta}^{(m)}\bigr),
\label{eq:a-gls}
\end{equation}
and the variance \eqref{eq:a-var} is the conditional variance plus that of the estimated trend,
\begin{equation}
V_*=\kappa_{**}-\boldsymbol\kappa_*^\top\boldsymbol\Sigma^{-1}\boldsymbol\kappa_*+\mathbf r_*^\top\mathbf H^{-1}\mathbf r_*.
\label{eq:a-var2}
\end{equation}
Equivalently, the predictor and
$\eta^2V_*$ are the posterior mean and variance of an observation at $c_*$ given the computed cells when the trend
coefficients have a flat prior~\cite[Sec.~2.7]{rasmussen2006gpml}.

Two properties of \eqref{eq:a-uk} and \eqref{eq:a-var} are central to the method. First, the weights $\mathbf w_*$ depend on
the cells' coordinates and on $\phi$, but not on $m$, so one set of weights $w_{jc}$ predicts all $M$ elements at once,
which is Eq.~\eqref{eq:krige}. Second, $V_*$ depends only on where the computed cells lie, not on their values,
so the placement can evaluate it for frames that have not been computed yet. Written per step $\tau$ of the window,
the constraint $\mathbf F^\top\mathbf w_*=\mathbf f_*$ reads
\begin{equation}
\begin{aligned}
\textstyle\sum_{c:\,\tau_c=\tau}w_{jc}&=\mathbf 1[\tau{=}k],\\
\textstyle\sum_{c:\,\tau_c=\tau}w_{jc}\,\mathbf u_c&=\mathbf 1[\tau{=}k]\,\mathbf u_j.
\end{aligned}
\label{eq:a-unbiased}
\end{equation}
The weights on the cells of step $k$ therefore reproduce any affine function of $\mathbf u$; with no other cells in the
window and only the two endpoints computed, \eqref{eq:a-unbiased} alone fixes them, and the fill is linear
interpolation in $u$. The weights on the cells of an earlier step sum to zero and cancel that step's trend, so such a
step contributes only residuals: mainly frame $j$'s own deviation from the trend at that step, if the frame was
computed there, carried to step $k$ as far as $\rho_t$ allows. The length scales set how far the influence of a
computed cell reaches, and the nugget how much a single cell is trusted. Accordingly, $V_*$ is smallest next to a
computed cell and grows with the distance to the computed cells in $\mathbf u$ and $\tau$.

\paragraph{Strength coordinates (lines~\ref{alg:l-warp} and~\ref{alg:l-rescale}).} A stationary kernel assumes that
the correlation of two cells depends only on their distance, the same everywhere on the axis, whereas many sliders
change slowly over some strength ranges and abruptly over others. The warped coordinate therefore measures how far the
output has moved along the axis. For $d=1$, line~\ref{alg:l-warp} sets the gap between frames $i$ and $i{+}1$ to the
$L_2$ distance between their flattened denoised estimates at the previous step (computed or filled), and the
coordinate to the normalized cumulative gap,
\begin{equation}
\begin{gathered}
g_i=\bigl\|\hat x(i{+}1,k{-}1)-\hat x(i,k{-}1)\bigr\|_2,\\
u_j=\textstyle\sum_{i<j}g_i\big/\sum_{i=0}^{N-2}g_i;
\end{gathered}
\label{eq:a-warp}
\end{equation}
at $k=0$, $u_j=j/(N{-}1)$. After the network has run on $C_k$, line~\ref{alg:l-rescale} brings in the distances of
the current step: for two consecutive computed frames $i<i'$ of $C_k$, every gap between them is rescaled as
\begin{equation}
g_l\leftarrow g_l\,
\frac{\|\hat x(i',k)-\hat x(i,k)\|_2}{\|\hat x(i',k{-}1)-\hat x(i,k{-}1)\|_2},
\quad i\le l<i',
\label{eq:a-rescale}
\end{equation}
so that the gaps keep their relative sizes and follow the change of the distance between the two computed frames, and
$\mathbf u$ is recomputed by \eqref{eq:a-warp}. At $k=0$ these gaps are instead set to
$\|\hat x(i',0)-\hat x(i,0)\|_2/(i'{-}i)$. The placement uses the coordinates of line~\ref{alg:l-warp}; the fit, the
fill and the weight update use those of line~\ref{alg:l-rescale}. On 2-D grids each axis is warped separately: the gap
$g_i$ is averaged over the grid lines parallel to the axis, the ratio in \eqref{eq:a-rescale} is the geometric mean
over the lines in which two consecutive computed points enclose the gap, and gaps that no line encloses take the median
of all ratios (at $k=0$, arithmetic means take the place of the geometric mean and the median).

\paragraph{Placement (line~\ref{alg:l-place}).} The placement at step $k$ uses the hyperparameters fitted at step
$k{-}1$ (the default $\phi_0$ of \cref{tab:constants} at $k=0$) and the coordinates of line~\ref{alg:l-warp}. For a
candidate set $C$ that contains the corners, $V_j(C)$ is \eqref{eq:a-var} for the cell $(j,k)$ with the observations
$\mathcal O_{<k}\cup\{(i,k):i\in C\}$. Under the fitted field, the expected squared error of the fill is
\begin{equation}
\mathbb E\,\bigl\|\hat v(j,k)-v(j,k)\bigr\|_2^2=M\eta^2V_j(C),
\label{eq:a-mse}
\end{equation}
so the objective $U(C)=\sum_{j\notin C}\gamma_jV_j(C)$ of Eq.~(1) is, up to the factor $M\eta^2$ and the weights
$\gamma_j$, the expected total squared error of the step's fill. Since the sampler step multiplies every velocity by
the same factor $\sigma_{k+1}{-}\sigma_k$, $U$ is also proportional to the expected squared error that the fill adds
to the latents at this step. The greedy rule of Eq.~(2) starts from the corners and adds the
frame $j\notin C$ that minimizes $U(C\cup\{j\})$ until $|C|=B_k$. In 1-D, $U$ is evaluated for every candidate by
solving \eqref{eq:a-uk}. On 2-D grids, the posterior covariance $\mathbf P$ of the cells of step $k$ (without the
nugget, so $V_j=P_{jj}+\nu$) is updated after each addition of a cell $i$ by
$\mathbf P\leftarrow\mathbf P-\mathbf P_{:i}\mathbf P_{i:}/(P_{ii}+\nu)$. This is the Gaussian conditioning of the
flat-prior posterior above on one more observation, so it gives the same $V_j$ as solving \eqref{eq:a-uk}. At the first step, with no earlier
observations, the default kernel makes the selection approximately uniform.

\paragraph{Fit (line~\ref{alg:l-fit}).} The covariance hyperparameters are estimated by restricted maximum likelihood
(REML)~\cite{cressie1993statistics}, the likelihood of $n{-}p$ independent linear combinations
$\mathbf a^\top\mathbf y_m$ with $\mathbf a^\top\mathbf F=\mathbf 0$. These combinations do not depend on the trend
coefficients, so $\boldsymbol\beta^{(m)}$ need not be estimated. For one element, the restricted log-likelihood is, up to a constant,
\begin{equation}
\begin{split}
-2\mathcal L_m(\phi,\eta^2)={}&(n{-}p)\log\eta^2+\log|\boldsymbol\Sigma|\\
&+\log|\mathbf H|+\mathbf y_m^\top\boldsymbol\Pi\,\mathbf y_m/\eta^2,
\end{split}
\label{eq:a-remlm}
\end{equation}
where $\boldsymbol\Sigma$ and $\mathbf H$ depend on $\phi$, and
$\boldsymbol\Pi=\boldsymbol\Sigma^{-1}-\boldsymbol\Sigma^{-1}\mathbf F\mathbf H^{-1}\mathbf F^\top\boldsymbol\Sigma^{-1}$
removes the trend ($\boldsymbol\Pi\mathbf F=\mathbf 0$). The fit treats the $M$ elements as independent replicates of
the field. A step offers only a few computed cells, but each of them contributes tens of thousands to about a million
latent elements, which together determine the few hyperparameters well. Summed over the replicates, the data enter only
through the Gram matrix $\mathbf G$ of the computed velocities, with entries $G_{cc'}=\langle v(c),v(c')\rangle$
computed in double precision:
\begin{equation}
\sum_{m=1}^M\mathbf y_m^\top\boldsymbol\Pi\,\mathbf y_m=\operatorname{tr}(\boldsymbol\Pi\mathbf G);
\label{eq:a-gram}
\end{equation}
once $\mathbf G$ is formed, the cost of the fit does not depend on the size of the
latent. Maximizing $\mathcal L=\sum_m\mathcal L_m$ over the sill gives
$\hat\eta^2(\phi)=\operatorname{tr}(\boldsymbol\Pi\mathbf G)/\bigl(M(n{-}p)\bigr)$, and substituting it leaves, up to
a constant, the criterion
\begin{equation}
-\tfrac2M\mathcal L(\phi)=(n{-}p)\log\hat\eta^2(\phi)+\log|\boldsymbol\Sigma|+\log|\mathbf H|.
\label{eq:a-reml}
\end{equation}
The length scales and the nugget are continuous, but we maximize $\mathcal L(\phi)$, \ie minimize \eqref{eq:a-reml}, over a fixed grid: the three kernel
families of \eqref{eq:a-kernels}, each $\ell_a$ (in units of $u$) among ten log-spaced values from 0.02 to 2,
\begin{equation}
\begin{aligned}
\ell_a&\in\{0.02\cdot100^{i/9}:i=0,\dots,9\},\\
\ell_t&\in\{0.7,1.5,3,6,12,30\},\\
\nu&\in\{0.001,0.01,0.03,0.1,0.3\},
\end{aligned}
\label{eq:a-grid}
\end{equation}
with $\ell_t$ in steps; this gives 900 candidates in 1-D and 9000 on 2-D grids, where each axis has its own length
scale. The whole grid is searched at the
first step and every $R$ steps after it ($k=0,R,2R,\dots$). At the other steps the search is local: all three
families, combined with the previous value of each of $\ell_1,\dots,\ell_d,\ell_t,\nu$ and its neighbors on the grid,
at most $3^{d+3}$ candidates (81 in 1-D). Each candidate needs only operations on $n{\times}n$ matrices. At the first
step all computed cells belong to one step, so \eqref{eq:a-reml} does not depend on $\ell_t$; the tie is broken toward
the smallest value, 0.7, from which the local search moves $\ell_t$ by at most one grid value per step until the next
search of the whole grid. When $n{-}p<2$, too few cells are computed to estimate a covariance and the field falls back
to the default $\phi_0$; when this happens at the first step, which occurs at the lowest budgets, the local search of
the next step starts from $\phi_0$. Its $\ell_a=0.3$ lies between two grid values, so the search takes the grid value
nearest to it in log scale, 0.258, and that value's two neighbors. Because the covariance hyperparameters are fitted online for every slider and step, they are
not tuned per model. Once $\phi$ is chosen, the sill $\hat\eta^2$ enters no decision: the weights and $V$ do not
depend on it, and it cancels in the normalization of the placement weights below.

\paragraph{Fill (line~\ref{alg:l-fill}).} Every frame $j\notin C_k$ receives the kriged velocity
$\hat v(j,k)=\sum_{c\in\mathcal O_k}w_{jc}\,v(c)$ of Eq.~(5), with the weights of \eqref{eq:a-uk} for the cell
$(j,k)$, the hyperparameters just fitted and the coordinates of line~\ref{alg:l-rescale}. It is applied to the frame's
own latent $x_k(j)$ in the sampler step (line~\ref{alg:l-step}), and its denoised estimate
$\hat x(j,k)=x_k(j)-\sigma_k\hat v(j,k)$ enters the coordinates of the next step.

\paragraph{Placement weights (line~\ref{alg:l-gamma}).} The weights $\gamma$ steer calls toward regions where the field
has recently been wrong. They start at 1, and after each step every computed frame $i\in C_k$ other than the corners
is predicted from the other cells $\mathcal O_k\setminus\{(i,k)\}$ with the same hyperparameters (leave-one-out),
which gives the weights $\mathbf w_{-i}$ and the variance $V_{-i}$. The normalized squared error
\begin{equation}
q_i=\frac{\|\hat v_{-i}(i,k)-v(i,k)\|_2^2}{M\hat\eta^2V_{-i}}
=\frac{\tilde{\mathbf w}_i^\top\mathbf G\,\tilde{\mathbf w}_i}{M\hat\eta^2V_{-i}},
\label{eq:a-loo}
\end{equation}
where $\tilde{\mathbf w}_i$ holds the weights $\mathbf w_{-i}$ on the other cells and $-1$ on the cell $(i,k)$, again
needs only the Gram matrix, because the error is $\sum_{c\in\mathcal O_k}\tilde w_{ic}\,v(c)$. By \eqref{eq:a-mse}, $q_i$ has expectation 1 under the fitted field, and $q_i>1$ marks a region where
the field was too confident. The errors are smoothed over the frames with a Gaussian of width $b$, normalized by their
median over all frames, clipped to $[\gamma_{\min},\gamma_{\max}]$ and averaged with the old weights at rate $\alpha$:
\begin{equation}
\begin{gathered}
\bar q_j=\frac{\sum_ie^{-h_{ji}^2/(2b^2)}\,q_i}{\sum_ie^{-h_{ji}^2/(2b^2)}},\\
\gamma_j\leftarrow(1{-}\alpha)\,\gamma_j+\alpha\,
\mathrm{clip}\Bigl(\frac{\bar q_j}{\operatorname{med}_{j'}\bar q_{j'}},\gamma_{\min},\gamma_{\max}\Bigr).
\end{gathered}
\label{eq:a-gamma}
\end{equation}
Here $h_{ji}$ is the distance between frames $j$ and $i$ in frames, or in grid units on 2-D grids, and the sums run
over the frames $i$ for which $q_i$ is computed; the smoothing also assigns weights to frames that were not computed. When
$C_k$ holds only the corners, $\gamma$ is unchanged. The constants $b$, $\gamma_{\min}$, $\gamma_{\max}$ and $\alpha$
are given in \cref{tab:constants}.

\paragraph{Budgets and the last step.} The budget $B=\sum_kB_k$ of a slider follows from its speed-up
(\cref{app:calls}) and is spread evenly over the steps,
\begin{equation}
B_k=\lfloor B/T\rfloor+\mathbf 1[k<B\bmod T].
\label{eq:a-budget}
\end{equation}
The $2^d$ corners are computed at every step, so $B_k\ge2^d$, and at the speed-ups evaluated here no step computes all frames. A frame that is not
computed at the last step therefore takes its last step with the kriged velocity; on \sGe at $4\times$, for example,
5 of the 21 frames are computed at every step, including the last. On \sDoF at $6\times$ only the two endpoints are
computed at the last 17 of the 30 steps. From the third of these steps on, the window holds only endpoint cells, so
$n{-}p=0$, \eqref{eq:a-unbiased} fixes the weights, and the fill is linear interpolation in $u$ between the endpoints'
velocities.

\paragraph{Options.} \Cref{tab:alt,tab:ablation-full} evaluate three options of the method. The \emph{fixed kernel}
replaces the REML fit by covariance hyperparameters fixed per setting, chosen on development sliders at the same speed-up.
\emph{Two placement rounds} place the budget of a step in two batches, choosing the second after the first has been
computed: the first round brings the computed set up to $2^d+\mathrm{round}\bigl((B_k-2^d)/2\bigr)$ frames (rounded
half to even) and the second to $B_k$, the coordinates are rescaled by \eqref{eq:a-rescale} after each round, and the
second round uses a provisional update of $\gamma$ from the first. The \emph{field on the denoised estimates} fits the field to the
denoised estimates $\hat x$ instead of the velocities, kriges them, and recomputes the velocity from the result; the
next paragraph compares it with the default fill.

\paragraph{Velocity fill and denoised-estimate fill.} Like keyframe blending, both fills combine computed frames with
scalar weights, and for the same weights they differ by a single term. A cell $c=(i,\tau)$ has
$\hat x(c)=x_\tau(i)-\sigma_\tau v(c)$. By \eqref{eq:a-unbiased}, the weights of any kernel sum to one over the cells
of step $k$ and to zero over those of each earlier step, so $\sum_cw_{jc}=1$. The velocity fill
$\hat v(j,k)=\sum_cw_{jc}v(c)$ therefore implies the denoised estimate
\begin{equation}
x_k(j)-\sigma_k\hat v(j,k)=\textstyle\sum_cw_{jc}\,\hat x(c)+\Delta_j,
\label{eq:a-x0fill}
\end{equation}
\begin{equation}
\begin{gathered}
\Delta_j=x_k(j)-\textstyle\sum_cw_{jc}\,\tilde x_k(c),\\
\tilde x_k(c)=\hat x(c)+\sigma_kv(c),
\end{gathered}
\label{eq:a-delta}
\end{equation}
where $\tilde x_k(c)$ is cell $c$'s latent carried to noise level $\sigma_k$ along its own predicted straight path
($\tilde x_k(c)=x_k(i)$ for the cells of step $k$). The velocity fill is thus the denoised-estimate fill
$\sum_cw_{jc}\hat x(c)$ plus $\Delta_j$, frame $j$'s own noisy latent minus the blend of its neighbors' latents; at the
first step every frame holds the shared noise $\varepsilon$, so $\Delta_j=0$. With $r=\sigma_{k+1}/\sigma_k<1$, the
sampler step of line~\ref{alg:l-step} gives, for the denoised-estimate fill,
\begin{equation}
x_{k+1}(j)=r\,x_k(j)+(1-r)\textstyle\sum_cw_{jc}\,\hat x(c),
\label{eq:a-x0step}
\end{equation}
and the same plus $(1-r)\Delta_j$ for the velocity fill. The two fills thus differ only in how much of the frame's own
latent they keep. The denoised-estimate fill shrinks frame $j$'s deviation from its neighbors by the factor $r$ at every
filled step and, at the last step ($\sigma_T=0$), returns exactly the interpolated denoised estimate. The velocity fill
keeps the deviation, so a frame that is not computed late in sampling still carries its own latent to the output
instead of a pure blend of other frames. $\Delta_j$ is small when all frames start from the same noise, the window is
short ($W{=}2$) and most frames were computed recently. How much the two fills differ in practice, where their weights
also differ, is measured in \cref{app:reverse}.

\paragraph{Exactness.} When the budget allows all frames to be computed at every step, neither the fill nor the
placement is used, so by construction \ours returns the full slider.

\section{Experimental setup}
\label{app:setup}
This section details the protocol of the experiments in \cref{sec:experiments}.

\subsection{Settings}
\label{app:settings}
A \emph{setting} combines a generative model, a slider method and a sampler. \Cref{tab:settings}
lists the six settings and \cref{tab:gen} their generation parameters; all samplers are Euler flow-matching samplers.
Each setting has \emph{development} sliders, on which the hyperparameters of \ours were fixed and the baselines were tuned,
and separate \emph{test} sliders, on which all results are reported. Development and test sliders share no photo,
caption, face, attribute pair or prompt. Except for the development sliders of \sGe and \sGt, both sets come from the same
slider families: the three edit categories of the UniSlider benchmark, 22 face attributes, and five video \emph{dials}
(TokenDial's term for a learned direction that controls one attribute): older, fluffy, East Asian, motion and kitten.

\emph{UniSlider edits} (\sUB, \sGe, \sGt). In each of these settings, the 240 test sliders are edits of photographs
from the UniSlider benchmark, 80 per edit category, drawn by stratified sampling; photos from the same session are kept
in the same split. The development sliders are 60 UniSlider edits (20 per category) on \sUB and 40 PIE-Bench edits on
\sGe and \sGt. The UniSlider adapter and benchmark are not yet publicly released.

{\sDoF}\emph{.} The prompts are captions of PIE-Bench images, allocated by edit type, excluding style changes, captions
under five words and duplicates.

{\sFace}\emph{.} Each grid combines a synthetic face (\cref{app:ethics}) with a pair of attributes. Of 240 generated
faces, 167 pass an image check, and of 802 candidate combinations of a face and an attribute pair, 63 pass a check by
\mbox{Qwen3-VL-8B} on probe images rendered with the full model. The strength range of each axis is set from the same probes,
and no attribute appears in more than six grids.

{\sVid}\emph{.} For each dial, the test set holds the first candidate prompts that pass filters on the slider's endpoints and on
metrics of the full slider: 10 each for older, fluffy and East Asian, 18 for motion and 7 for kitten. The East Asian
dial enters all video metrics and the human study but, like all edits of apparent ethnicity, is not shown in figures
(\cref{app:ethics}).

\emph{Speed-ups.} Each setting is evaluated at two or three target speed-ups; the one reported in \cref{tab:main} is its \emph{main speed-up}. Most settings use $2$, $4$ and $6\times$. \sFace uses $3$, $5$ and
$10\times$ because its grids are larger, and \sUB uses $1.5$ and $3\times$ because with four steps a step cache can
skip at most three of the four steps of a frame. The speed-up that a method actually achieves on the test sliders (its
\emph{measured} speed-up, printed in the tables) can differ slightly from the target (\cref{app:calls}).

\begin{table*}[t]
\centering
\scriptsize
\setlength{\tabcolsep}{3.5pt}
\caption{\textbf{Generation settings.} $T$: number of denoising steps. Guidance: classifier-free guidance (CFG) with its
scale and the resulting model calls per step and frame, or guidance distilled into the model (one call per step) with its
guidance value where applicable. Strengths: number of frames $N$ and how the strength $s$ enters the
slider method. Lightning: the 8-step distilled LoRA of Qwen-Image-Edit (V1.0). All frames of a slider share one initial
noise.}
\label{tab:gen}
\begin{tabular}{@{}llllll@{}}
\toprule
Setting & Model and slider method & Resolution & $T$, guidance & Strengths & Dev / test sliders \\
\midrule
\sUB & FLUX.2-klein 4B + UniSlider & long side $\le$768$^{a}$ & 4, none & $N{=}21$, $s_j=j/20$, LoRA $1-s$ & 60 / 240 \\
\sGe & Qwen-Image-Edit + Lightning, GRAG & ${\approx}1024^2$ area$^{b}$ & 8, distilled & $N{=}21^{c}$, GRAG $\delta=1.5-0.5s$ & 40 / 240 \\
\sGt & Qwen-Image-Edit, GRAG & ${\approx}1024^2$ area$^{b}$ & 24, CFG 4 (2 calls) & as \sGe & 40 / 240 \\
\sDoF & FLUX.1-dev + Bokeh Diffusion$^{d}$ & $512^2$ & 30, distilled 3 & $N{=}20$, defocus level 0--30 & 40 / 128 \\
\sFace & FLUX.1-Kontext + SliderEdit & $1024^2$ & 12, distilled 3.5 & $10{\times}10$, $\alpha=1-2s$ per axis$^{e}$ & 32 / 63 \\
\sVid & Wan2.1-T2V-1.3B + TokenDial & $832{\times}480$, 41 frames$^{f}$ & 50, CFG 5 (3 calls$^{g}$) & $N{=}20$, dial range$^{h}$ & 29 / 55 \\
\bottomrule
\multicolumn{6}{@{}p{\textwidth}@{}}{$^{a}$UniSlider preprocessing (down-sizing only, to multiples of 16).
$^{b}$Aspect ratio kept; frames are resized back to the source size for scoring. $^{c}$Development sliders: $N{=}20$.
$^{d}$Pivot at defocus level 15, grounding in the first 18 of 30 steps, LAB color transfer of every frame onto the pivot.
$^{e}$Strength range set per grid and axis. $^{f}$Appearance dials, with the official mask on the target word; motion:
$672{\times}384$, 33 frames, no mask. $^{g}$Negative, positive and dial passes. $^{h}$Dial value $lo+s_j(hi-lo)$ with
$s_j=j/19$: older $[-2,6]$, fluffy and kitten $[0,4]$, East Asian $[0,3]$, motion $[-5,5]$.}
\end{tabular}
\end{table*}

\subsection{Baselines}
\label{app:baselines}
The baselines belong to the two families of \cref{sec:setup}. \emph{Per-frame acceleration} renders the $N$ frames as
separate generations and reduces the cost of each, with a step cache or by sampling with fewer steps.
\emph{Keyframe interpolation} renders a few evenly spaced strengths, the \emph{keyframes}, with the full model and fills
the frames between them after sampling. We also adapt a method that shares the early denoising steps of related prompts.

\paragraph{Caching methods.}\phantomsection\label{app:cachedetails} A step cache saves model calls along the denoising steps of one
generation: at some steps it skips the network, or part of it, and replaces the skipped output with a cached or
forecast one. \emph{Reuse} caches skip part of the network or whole steps and reuse cached
features~\cite{ma2024deepcache,selvaraju2024fora,chen2024deltadit,zhao2024pab,zou2025toca}.
\emph{Adaptive} caches decide when to skip from an inexpensive indicator. TeaCache~\cite{teacache2025} uses the change of
the timestep-modulated input, MagCache~\cite{magcache2025} the magnitude ratio of successive residuals calibrated on one
sample, and Cache-DiT~\cite{cachedit} the residual change of its first blocks; SeaCache~\cite{seacache2026},
DiCache~\cite{dicache2026} and EasyCache~\cite{easycache2025} use spectral, probe-based and runtime indicators.
\emph{Forecasting} caches predict the skipped output from several past steps: TaylorSeer by a Taylor
expansion~\cite{taylorseer2025}, FreqCa per frequency band~\cite{freqca2025}, and Spectrum on a Chebyshev
basis~\cite{spectrum2026}. DPCache~\cite{dpcache2026} and LeMiCa~\cite{lemica2025} plan the schedule of computed steps in
advance. Sparse-attention methods~\cite{svg2,radialattn,sta,spargeattn} reduce the cost of each call instead of skipping
calls and could be combined with \ours. Their gain is bounded, however: at the sequence lengths of our video model (9K--17K
tokens), attention takes about 33--45\% of a call, so even an attention kernel three times faster than dense attention
would make a call at most about $1.4\times$ faster.

\paragraph{Implementation.} Each cache runs from its official code release. Where a release does not support our
model or pipeline, we port it to our code and keep its cached quantities, its rule for deciding when to skip and its
predictor of skipped outputs. We port MagCache to the diffusers library on \sGt, Spectrum on \sUB, \sGe and \sFace,
FreqCa on \sUB, \sDoF and \sFace (with an FFT in place of the DCT), and EigenCache in the four settings where it runs
(\sUB, \sGe, \sDoF and \sFace). On \sVid, we port EasyCache, TaylorSeer, Spectrum, SeaCache, DiCache and Cache-DiT,
and TeaCache, MagCache and LeMiCa reproduce the schedules of their releases. With every step computed, each baseline
reproduces the full slider pixel for pixel. MagCache is calibrated with its release's procedure
on 8 development sliders (\sDoF) or 4 grids (\sFace) and uses the release's ratios on \sGt and \sVid; TeaCache uses the
release's FLUX polynomial and Wan schedule.

\paragraph{Tuning and selection.} Only documented parameters are tuned, within their documented ranges (MagCache
threshold $\le$.24, $K\le6$ and retention ratio $\ge$.2; TeaCache $\le$.8 on FLUX and $\le$.10 on Wan2.1-T2V-1.3B;
DiCache and EasyCache $\le$.2 on Wan2.1; SeaCache $\le$.35; TaylorSeer interval $\le$9; Spectrum $\alpha\le3$); a configuration that is no more aggressive in every parameter than a published one is also in range. Warm-up and
first-enhance steps, which the releases give for their own numbers of sampling steps, are scaled to the number of steps
of each setting, except on \sUB, where we applied the published counts unscaled; one warm-up or first-enhance step
therefore lies beyond the presets on \sUB but not in the other settings. For
each method and setting, we ran one sweep of configurations, fixed in advance, on the development sliders. For each
target speed-up, we select the configuration with the lowest mean DreamSim among those whose model calls on the
development sliders lie within $\pm$15\% of those of \ours (the \emph{call band}; cache parameters are discrete, so
their calls cannot match exactly). On \sVid, we select the configuration in the band whose calls are closest to those
of \ours. \Cref{tab:configs} lists the selected configurations. On the test sliders, a configuration counts as
\emph{matched} if it uses at most 15\% more calls than \ours (\cref{app:legend}).

In every table, $^{\dagger}$ marks a configuration beyond its method's published presets or documented range, and
$^{\S}$ one that is not matched; a row can carry both marks, and neither kind of row is ranked. Where only $^{\dagger}$
configurations reach a target speed-up, we say that no cache reaches it within its presets. In \cref{tab:main}, the
two $^{\dagger}$$^{\S}$ rows are FreqCa and Spectrum on \sUB, where no cache reaches the budget within its documented
range (\cref{sec:setup}).

\Cref{fig:speedup}A shows the rows of \cref{tab:main}, these two included, with every cache in color.
\Cref{fig:speedup}B shows, at their measured speed-ups, the configurations of \ours, fewer steps, the latent blend and
the caches in the per-setting tables (\cref{app:tables}) and the call-matched latent blends of \cref{tab:main-full},
except fewer steps on \sDoF, the Qwen recipe of FreqCa and the calibrated fewer steps on \sUB, and the $^{\dagger}$
configurations; of the latter it shows only, in gray, TeaCache, DiCache, EasyCache and MagCache at $4\times$ and
TeaCache at $6\times$ on \sVid. EigenCache is placed at its time-charged speed-up. Panel B also shows further configurations within each
cache's published presets that are not in the tables, drawn with the same filled markers. In panel B, a cache is
colored if it has the lowest mean DreamSim among the matched caches within their presets at one of the target
speed-ups, or among these further configurations of its setting; the other caches are gray.

\paragraph{Coverage.} Of the eleven caches that we evaluate (\cref{tab:configs}), the test tables include four on \sUB and \sGe (FreqCa, Spectrum, Cache-DiT and
EigenCache), three on \sGt (FreqCa, MagCache and Cache-DiT), seven on \sDoF, six on \sFace and nine on \sVid. We
reproduced published numbers of MagCache, TeaCache, TaylorSeer and FreqCa on FLUX, of SeaCache and Spectrum, and of
EigenCache (in its own pipeline).

\paragraph{Fewer steps.} This baseline samples every frame with fewer denoising steps and keeps classifier-free
guidance where the model uses it. On \sGe it keeps the 8-step Lightning schedule and reuses the last computed velocity at the skipped
steps; elsewhere it runs the standard sampler with fewer steps. Where a target needs a fractional number of steps per
frame, a fixed set of frames spread evenly over the strengths takes one more step than the others: 8 of the 21 frames
on \sGe at $2\times$ (5 of the 8 steps instead of 4), and 7 of the 21 frames on \sGe at $6\times$ and on \sUB at
$3\times$ (2 steps instead of 1). It was not run on \sVid.

\paragraph{Shared trunk.} Decatur et al.~\cite{decatur2025reusing} let related prompts share their early denoising
steps. We adapt their official code so that the strengths of a slider share these steps instead. A hierarchical clustering tree (Ward linkage) over the strengths decides which neighboring strengths share one model
call at each step; a shared call is conditioned on the mean of the group's conditionings. The groups split as a
threshold decreases linearly to zero at the last step, so every frame has its own final step. We set the threshold
from call counts alone, to the value whose call count is closest to $2\times$, and ran the method on \sGe and \sGt at
$2\times$.

\paragraph{Keyframe interpolation.} Latent blending computes each frame between two keyframes as a linear mix of the
two keyframes' final latents, weighted by the frame's position between them; pixel blending mixes their decoded frames
in the same way. Keyframes + RIFE instead interpolates these frames with the arbitrary-timestep model of the frame
interpolator RIFE~\cite{huang2022rife}, evaluated at each frame's position between its two keyframes (per video frame on \sVid and
separably along the two axes on \sFace). We use the largest number of keyframes $K$ within the call band of \ours, or,
on \sFace and on \sDoF at $6\times$, the count nearest to its calls; the captions of the per-setting tables
(\cref{app:tables}) give $K$. Because $K$ is an integer, the keyframes can use more calls than \ours, for example 1.52
calls per frame against 1.34 on \sUB at $3\times$. In these cases (\sUB at $3\times$, \sDoF and \sVid at $4\times$), the
keyframe rows of \cref{tab:main,tab:main-full} render each slider with one of the two neighboring keyframe counts,
assigned by a fixed rule that does not depend on the content, so that the mean calls match those of \ours to within 1\%.

\begin{table*}[t]
\centering
\scriptsize
\setlength{\tabcolsep}{3pt}
\caption{\textbf{Selected baseline configurations} at each target speed-up (in parentheses: the corresponding targets
on \sUB{} / \sFace). FreqCa N$a$F$b$: full computation every $a$ steps after the first $b$ steps (on \sUB, with the
release's cache functions for FLUX or for Qwen-Image); EigenCache: as FreqCa, or B$a$F$b$ with $a$ computed steps chosen
by its greedy selection; Spectrum w$a$\,$\alpha b$: $a$ warm-up steps and $\alpha=b$; MagCache: threshold / maximum
consecutive skips / retention ratio; TeaCache, SeaCache, DiCache and
EasyCache: threshold; TaylorSeer: interval / Taylor order / first steps computed in full; Cache-DiT: residual-difference
threshold R with W warm-up steps, of its dual-block cache (DBCache; on \sUB also with its steps-computation mask, SCM, and
TaylorSeer calibrator); LeMiCa: budget; Shared trunk: grouping threshold. These letters abbreviate each method's own
parameters and are unrelated to the symbols of \cref{app:method}. $^{\dagger}$: beyond the published presets or
documented range. --: no configuration reaches this speed-up within the documented range, or no such target.}
\label{tab:configs}
\begin{tabular}{@{}p{1.6cm}p{5.9cm}p{5.3cm}p{4.0cm}@{}}
\toprule
Setting & $2\times$ ($1.5\times$ / $3\times$) & $4\times$ ($3\times$ / $5\times$) & $6\times$ (-- / $10\times$) \\
\midrule
\sUB & FreqCa N2F3 (FLUX and Qwen recipes); Spectrum w3 $\alpha$.75; EigenCache N4F3; Cache-DiT R.8 (DBCache), R.35 (SCM+DBCache+TaylorSeer) & FreqCa N2F1$^{\dagger}$ (FLUX recipe); Spectrum w1 $\alpha$.75$^{\dagger}$; Cache-DiT W1 R.8$^{\dagger}$ (DBCache) & -- \\
\sGe & FreqCa N3F2; Spectrum w2 $\alpha$.75; EigenCache N2F1; \mbox{Cache-DiT} W1 R.8$^{\dagger}$; Shared~trunk .287 & FreqCa N4F1; EigenCache N7F1 & -- \\
\sGt & FreqCa N2F3; MagCache .12/5/.2; \mbox{Cache-DiT} R.24; Shared~trunk .2496 & FreqCa N6F3 & FreqCa N6F1 \\
\sDoF & FreqCa N2F3; Spectrum w5 $\alpha$.25; MagCache .06/2/.2; TeaCache .3; TaylorSeer 3/2/3; EigenCache B16F3; Cache-DiT W1 R.24$^{\dagger}$ & FreqCa N5F2; Spectrum w1 $\alpha$1; EigenCache N7F3; MagCache .4/5/.04$^{\dagger}$; TeaCache 1.0$^{\dagger}$; TaylorSeer 10/1/3$^{\dagger}$; Cache-DiT W1 R.8$^{\dagger}$ & FreqCa N8F1; MagCache 1.5/8/.04$^{\dagger}$; TeaCache 3$^{\dagger}$; TaylorSeer 20/1/1$^{\dagger}$; EigenCache B4F1$^{\dagger}$ \\
\sFace & FreqCa N4F2; Spectrum w2 $\alpha$3; MagCache .12/4/.2; TaylorSeer 3/1/1; EigenCache N7F3; Cache-DiT W2 R.8$^{\dagger}$ & FreqCa N6F1; TaylorSeer 6/1/1; EigenCache N6F1 & -- \\
\sVid & TeaCache .08; MagCache .095/2/.2; TaylorSeer 2/1/1; Spectrum w5 $\alpha$0; SeaCache .2; DiCache .08; LeMiCa 25; Cache-DiT R.24 & TeaCache .225$^{\dagger}$; MagCache .24/6/.1$^{\dagger}$; TaylorSeer 4/2/1; Spectrum w5 $\alpha$1; EasyCache .5$^{\dagger}$; DiCache .8$^{\dagger}$; LeMiCa 14; SeaCache .6$^{\dagger}$; Cache-DiT W8 R.32$^{\dagger}$ & TeaCache .545$^{\dagger}$; MagCache 1.365/12/.1$^{\dagger}$; TaylorSeer 7/1/1; Spectrum w4 $\alpha$2.5; SeaCache 1$^{\dagger}$; Cache-DiT W2 R.32$^{\dagger}$ \\
\bottomrule
\end{tabular}
\end{table*}

\subsection{Model-call accounting}
\label{app:calls}
Every cell (a frame at a step) of every method is charged a cost in model calls, and the cost of a slider is the sum
of these charges. A computed cell costs one call per guidance branch. A filled cell of \ours is charged 0.002 calls
per branch for the kriging overhead; the wall-clock times of \cref{app:walltime} measure the full cost of the fit. A step
cache also has \emph{reduced steps}, at which it skips all or part of the network. Each is charged the fraction of a
full call's time that it takes: the median time of a reduced step over that of a full step, measured with CUDA events.
The speed-up of a method is the full slider's calls divided by the method's mean calls over
the valid test sliders.

\emph{EigenCache.} The forecast steps of EigenCache run its kriging on the CPU, so their time depends on the CPU load.
We therefore measured them in a separate run on an otherwise idle A100, on three test sliders per setting. A forecast
step costs .11 of a full call on \sUB, .05 and .04 on \sGe, .18 on \sDoF, and .10 and .08 on \sFace.

\emph{Measured speed-ups.} Baselines are matched (\cref{sec:setup}) to the calls that \ours actually
uses on the test sliders. On \sGe and \sGt, the measured speed-ups of \ours differ slightly from the targets because its
budgets are cell counts fixed on the development sliders, which have $N{=}20$ frames, while the test sliders have
$N{=}21$. On \sFace and on \sDoF at $6\times$, it comes from the budgets, whole numbers of cells fixed in development,
and from the 0.002 calls charged per filled cell: on \sFace at $10\times$, for example, 10 of the 100 grid points are
computed per step and the 1080 filled cells add 2.2 calls, which gives $9.82\times$. On \sVid, the difference comes
from the mask pass described next.

\emph{Shared calls.} On \sDoF, Bokeh Diffusion runs one \emph{pivot} trajectory per slider (30 calls at a fixed
defocus) to which all frames refer; as in the official code, each call of a frame processes the frame and the pivot in
one batch. The pivot is counted for every method, so the full slider costs $30+30/20=31.5$ calls per frame (its own 30
calls and the pivot's 30 calls shared by 20 frames). On \sVid, the localized appearance dials of TokenDial first run a
\emph{mask pass} that computes the mask on the target word (100 calls per slider), which is also counted for every
method. The keyframe rows charge this pass as 5 calls per keyframe rather than 100 calls per slider, which slightly
favors them: six keyframes on an appearance slider then reach $3.33\times$ instead of $3.10\times$.

\subsection{Valid sliders}
\label{app:valid}
An accelerated method is measured by how closely it reproduces the full slider, and this fidelity is not informative
when the full slider itself fails, for example when it does not make the intended change or corrupts the image. The
main tables therefore use only \emph{valid} test sliders, whose full slider passes the check below; \cref{tab:all-summary}
also reports all sliders. Validity is decided on the full slider alone and is therefore the same for every method. The
check uses the vision-language model (VLM) Gemini 3.1 Pro at temperature 0. Each call asks one question and returns
the probability $p\in[0,1]$ that the answer is yes; a slider is valid if it passes every question.
\emph{Direction} is asked at the highest strength and passes if $p\ge\,.70$: ``The first image is the original. The
second is an edited version of it, made with the instruction `\emph{instr.}'. Does the second image change in roughly
the direction this instruction asks for? Answer Yes even if the edit is weaker or stronger than asked, or the model
understood the instruction a bit differently [\dots], as long as the change clearly moves toward what the instruction
describes.'' \emph{Failure} is asked at the middle strength and passes if $p\le\,.50$: ``[\dots] Is the second image
broken or replaced: a different scene, a different main subject or person, or heavy artefacts that ruin the image?
Changes that come with the edit, and moderate changes in colour, lighting, pose, background detail or style, do NOT
count.''

The reference (the first image in the prompts) is the source photo for the UniSlider edits, where the frame at the
\mbox{lowest} strength must also not show the edit yet ($p\le\,.30$, and DreamSim to the source $\le\,.08$). On \sDoF and \sVid it
is the frame at the lowest strength, with one fixed instruction per benchmark or dial, and on \sFace both axes are
checked. The thresholds were set from pass counts on development sliders, using full-slider renders only. Rerunning the
check with Claude Opus 5.5 gives valid sets that agree with ours on \filteragree\% of the \filtern{} test sliders
(Cohen's $\kappa=\filterkappa$; \cref{tab:filter}).

\begin{table}[h]
\centering
\scriptsize
\setlength{\tabcolsep}{3pt}
\caption{\textbf{Validity check with two VLMs}: valid test sliders under Claude Opus 5.5 and under Gemini 3.1 Pro
(used in this paper), raw agreement (\%), Cohen's $\kappa$ [95\% bootstrap interval], and the sliders valid under only
one of the two.}
\label{tab:filter}
\resizebox{\linewidth}{!}{%
\begin{tabular}{@{}lrrrrcrr@{}}
\toprule
Setting & Test & Opus & Gemini & Agr. & $\kappa$ & Opus only & Gemini only \\
\midrule
\rowsinput tables/rows_filter_agreement.tex
\bottomrule
\end{tabular}}
\end{table}

\subsection{Metrics and judges}
\label{app:metrics}

\paragraph{Metrics.} The \emph{reference-based} metrics compare each frame of a method with the frame of the full
slider at the same strength, so they measure how faithfully an accelerated method reproduces the full slider.
DreamSim~\cite{fu2023dreamsim} is a learned perceptual distance, 0 for identical images; we use its ensemble model at
$224^2$, with the distance $1-\cos$ of the two embeddings. For each slider we average DreamSim over the frames, and
\emph{Worst} is its maximum over the frames; both are then averaged over sliders. For video, a slider frame is a clip,
and its DreamSim is the mean over the clip's video frames. PSNR is computed from the slider's mean squared error on
8-bit RGB (capped at 99\,dB), SSIM with a Gaussian window ($\sigma{=}1.5$; on video, a uniform $7{\times}7$ window per
video frame), and LPIPS with AlexNet features. The \emph{reference-free} measures assess a frame on its own:
LIQE~\cite{zhang2023liqe} is a learned image-quality score, and the VLM judges below give the artifact rate and a
perceptual-quality rating. Two measures apply to video only: \emph{Flicker} is the mean absolute second difference of
the pixel values along the strength axis, and \emph{Temp.} is the mean DreamSim between consecutive video frames of a
clip.

\paragraph{VLM judges.}\phantomsection\label{app:facejudge} Gemini 3.1 Pro\footnote{Model identifier
\texttt{gemini-3.1-pro-preview}.} gives the artifact rate and PQ in \cref{tab:main,tab:main-full}, except the artifact
rate on \sDoF, which Qwen3-VL-30B gives (marked $^{q}$; see below), and the artifact rates in \cref{tab:ablation,tab:kf-where}. It judges each image alone, without the other frames or the reference, on the
valid sliders. Half of the judged images are random interior frames (neither endpoints nor corners), and half lie at
the sharpest transitions of the full slider. We judge one image of each kind per image slider, three of each per face
grid, and six (strength, video frame) pairs of each per video slider. The sharpest transition is the interior frame whose two
neighbors in the full slider differ most in DreamSim (on \sFace, summed over both axes). Both halves are chosen from the
full slider alone, so every method is judged on the same frames. The artifact prompt (temperature 0) asks for
\emph{mixing artifacts} as one category: double exposure, see-through objects, duplicated contours, cross-fades, and
warping or tearing; intended transparency, reflections, motion blur and depth-of-field blur are excluded. The
\emph{artifact rate} of a method is the percentage of its judged frames that the judge flags, and $\Delta$Artifact is
this rate minus that of the full slider on the same frames, in percentage points. PQ (perceptual quality, 0--10) uses
the VIEScore perceptual-quality prompt verbatim with a low thinking level and is the minimum of its naturalness and
artifact scores.

\paragraph{Judge validation against human labels.}\phantomsection\label{app:judgeval} Two raters labeled 550 test frames for mixing
artifacts in two rounds, with one rater and a disjoint set of frames per round: 200 frames from \sGe, \sUB, \sVid and
\sDoF, then 350 from all six settings. Each round is stratified by setting, method group (full slider, \ours, keyframe
baselines, caches and fewer steps) and judge verdict, with frames that the judges flag or disagree on oversampled. In
total, 119 frames are labeled positive. The raters were consistent on repeated frames (the same label in 13 of 15 cases in the first round
and 20 of 20 in the second). \Cref{tab:judgeval} gives each judge's AUC against these labels, the probability that a
frame labeled positive receives a higher judge score than a frame labeled negative (0.5: chance). Over all frames the
two judges are close (.76 and .75); Gemini~3.1~Pro, our primary judge, is better on the image-edit settings (.80
against .76) and on \sVid (.77 against .71). On \sDoF it is near chance (.48), so the artifact rate of \sDoF is judged
by Qwen3-VL-30B (.79).

\paragraph{Human labels on \sFace.}\phantomsection\label{app:facelabels} On \sFace, both judges agree less with the raters (AUC .63 and .55, on 93 labeled
frames). The human labels themselves, however, show the same advantage of \ours as the judges: weighted as in
\cref{tab:judgeval}, the share of frames that the raters flag minus that of the full slider is $+7$ points (95\%
interval $[0,+17]$) for \ours, against $+42$ $[+22,+68]$ points for the latent blend and $+23$ $[+1,+46]$ points for
the caches, for which the judge's excess is far larger (about $+80$ points in \cref{tab:main}). On this setting, the lower
artifact rate of \ours than of the latent blend and the caches (\cref{tab:main,tab:main-full,tab:set-faces}) is thus
supported by the raters directly, on a smaller sample than the judges see.
\begin{table}[t]
\centering\scriptsize\setlength{\tabcolsep}{4pt}
\caption{\textbf{Automatic artifact judges against human labels} (550 frames, two rounds): weighted AUC [95\% bootstrap
interval] of each judge's score for the human label ``mixing artifact'' (0.5: chance). Frames (positive): labeled
frames and, in parentheses, those labeled positive. Image edit: \sGe, \sGt and \sUB. Each frame is weighted by the
inverse of its sampling probability within its round, and each round counts in proportion to its frames.}
\label{tab:judgeval}
\resizebox{\linewidth}{!}{%
\begin{tabular}{@{}lccccc@{}}
\toprule
 & Image edit & \sFace & \sVid & \sDoF & All six \\
\midrule
Frames (positive) & 282 (58) & 93 (25) & 120 (30) & 55 (6) & 550 (119) \\
\midrule
Gemini 3.1 Pro & .80 [.73, .87] & .63 [.51, .74] & .77 [.67, .92] & .48 [.26, .59] & .76 [.72, .80] \\
Qwen3-VL-30B & .76 [.70, .80] & .55 [.43, .65] & .71 [.63, .82] & .79 [.67, .92] & .75 [.71, .79] \\
\bottomrule
\end{tabular}}
\end{table}

\paragraph{Second judge.}\phantomsection\label{app:qwen} To check that the artifact comparison does not depend on one judge,
\cref{tab:qwen} repeats the artifact comparison of \cref{tab:main} with a second VLM, Qwen3-VL-30B (A3B-Instruct,
temperature 0), on the same frames. Its absolute rates are not comparable with those of the Gemini judge, so the table
prints differences to \ours. Under this judge, no accelerated baseline of \cref{tab:main} is flagged significantly less
often than \ours. As under the Gemini judge (\cref{tab:ablation}), uniform placement is flagged more often than \ours on
\sGe and \sFace ($+6.9$ and $+23.2$ points) and as often on \sVid. LeMiCa on \sVid is flagged less often than \ours
under the Gemini judge ($-8.3$ $[-14.5,-2.6]$ points) but on par with \ours under this judge ($-0.4$); its videos also
move less (dynamic degree 37.1 against 43.8 for the full slider, \cref{tab:vq}).

\begin{table}[t]
\centering
\scriptsize
\setlength{\tabcolsep}{3.0pt}
\caption{\textbf{Second judge}: artifact rate of each method minus that of \ours (percentage points) under
Qwen3-VL-30B, judged on the same frames as the Gemini columns, for the rows of \cref{tab:main} and for uniform
placement (\cref{tab:ablation}). Positive: flagged more often than \ours. \sUB and \sVid: keyframe rows at matched
calls, as in \cref{tab:main}. $^{*}$, $^{\circ}$: significantly more / less often than \ours; --: not a row of that setting.
Other marks: \cref{app:legend}.}
\label{tab:qwen}
\resizebox{\linewidth}{!}{%
\begin{tabular}{@{}lccccc@{}}
\toprule
vs \ours & \sGe & \sGt & \sUB & \sFace & \sVid \\
\midrule
\rowsinput tables/rows_qwen.tex
\bottomrule
\end{tabular}}
\end{table}

\subsection{Timing protocol}
\label{app:timing}
Wall-clock time is measured on one A100-SXM4-80GB with one process per GPU, on the same five test sliders per setting
for every method, excluding warm-up. Times are end to end, from loading the inputs to decoding the last frame, and
exclude writing files. Every method, \ours included, processes one frame per forward pass, without batching frames. A
wall-time speed-up (Wall in \cref{tab:main}) is the median over sliders of the ratio of the full slider's time to the
method's time on the same slider. The keyframe blends were timed in a separate session with the same protocol, in which the full slider
was timed again.

\paragraph{Keyframe blends.}\phantomsection\label{app:kfwall} Latent blending decodes every frame and pixel blending only the
keyframes, so the pixel blend is faster. The difference is largest on video, where each decode is a whole clip: with
the six keyframes of \cref{tab:set-video} at $4\times$, the pixel blend is 3.29$\times$ and the latent blend
3.01$\times$ faster than the full slider end to end. The time of keyframes + RIFE is that of the pixel blend with the blending step replaced
by the measured time of the RIFE interpolation.

\subsection{Human-study protocol}
\label{app:studyprotocol}
In the human study (\cref{tab:study}), raters compare \ours side by side with one other method on
the same slider and answer three preference questions.
\emph{Sliders.} The study has four parts of 10 test sliders each: \sGe ($4\times$), \sUB ($3\times$), \sFace ($5\times$)
and \sVid ($4\times$). The sliders are drawn with a fixed seed from the valid sliders whose full slider the Gemini judge
does not flag. In each part, five are drawn at random and five from the sliders on which the judge flags an artifact
for at least one accelerated method, \ours included; \cref{tab:study} pools the two halves.
\emph{Comparisons.} Each slider appears in six comparisons of \ours with another method: the full slider, fewer steps,
two caches, keyframes with a latent blend, and keyframes with RIFE, with the keyframe counts of the per-setting tables
(\cref{app:tables}). The caches are those of \cref{tab:main}; on \sGe, which has one, the second is Spectrum at
$2\times$. On \sUB they are FreqCa$^{\dagger}$$^{\S}$ and Spectrum$^{\dagger}$$^{\S}$, which run beyond their published presets,
since no cache reaches the budget within them, and use 1.5--1.6 times the calls of \ours; fewer steps there samples 2
of the 4 steps. On \sVid, where fewer steps was not run, TeaCache$^{\dagger}$ at $4\times$ takes its place. The two sliders are shown side by side, unlabeled and at native resolution; raters step through
the strengths (on \sFace, through the grid), and a strip below the sliders shows their difference at each strength.
\emph{Questions.} Which slider changes more smoothly and consistently, without flicker or jumps in parts that should
stay the same? Which has fewer artifacts? Which is better overall? Each question requires a choice of A, B or
``no preference'', and raters were asked to use ``no preference'' sparingly.
\emph{Design.} The 240 comparisons are spread over 15 balanced forms of 32, so that each comparison is rated twice, with
\ours on opposite sides, and no form shows a slider twice. Each form adds three attention checks, an obvious pair and
two repeated comparisons. Fifteen raters took part: eleven completed a full form and four answered part of one (31
comparisons in all), which gives the 383 judgments of \cref{tab:study}; the checks exclude none of them.
\emph{Analysis.} For each question and method, the net preference for \ours is the share of ratings that prefer \ours
minus the share that prefer the other method. The image parts are pooled, and \sVid is reported separately.

\subsection{Ethics and licenses}
\label{app:ethics}
The face grids of the test set use synthetic faces generated with FLUX.1-dev from a pool balanced over age, gender and
ethnicity, and all reported results on faces are computed on them. A real portrait is edited only in \cref{fig:strips},
as an illustration; it is a photograph from FFHQ whose license permits reuse with attribution (see Image credits
below), and it is not used for any reported result. Edits that change skin tone or apparent ethnicity are excluded from the face
grids and from all figures. Attribute sliders on faces can be misused to alter a person's appearance; \ours only
accelerates existing slider methods and adds no new editing capability. FLUX.1-Kontext, FLUX.1-dev and Bokeh Diffusion
are under non-commercial research licenses; FLUX.2-klein 4B, Qwen-Image-Edit, the Lightning LoRA, Wan2.1 and TokenDial
under Apache-2.0; and GRAG under MIT. %
The PIE-Bench images and captions (the development sliders of \sGe and \sGt, the second test set of \cref{app:pie} and
the depth-of-field prompts) are under non-commercial research terms. The photographs of the UniSlider edits (test
sliders of \sUB, \sGe and \sGt) come from the MIT-Adobe FiveK dataset and are under research terms.

\paragraph{Image credits.}\phantomsection\label{app:credits} \Cref{fig:teaser}: photograph by Pietro De Grandi on Unsplash (photo id
ziaC0m4Pk5w), used under the Unsplash License. \Cref{fig:strips}: photograph ``Waterfront 26th Sept 2009 073'' by
gill\_penney on Flickr, licensed under CC BY 2.0 and taken from the FFHQ dataset (image 38025; the dataset compilation
is released by NVIDIA under CC BY-NC-SA 4.0); the frames shown are edits of it by the slider model. Both photographs are
illustrations, not test sliders.

\section{Results}
\label{app:results}
This section gives the complete results: all columns of the main comparison (\cref{tab:main-full}), wall-clock time and
memory (\cref{app:walltime}), video quality (\cref{app:vq}), a second test set (\cref{app:pie}), the complete ablations
(\cref{app:ablations}) and the results of every setting at every speed-up (\cref{app:tables}).

\subsection{Table conventions}
\label{app:legend}
All result tables share the column names and marks defined here; arrows in the column heads indicate whether higher
or lower is better.

\emph{Columns.} Speed-up (Compute Ratio in \cref{tab:main-full}) is the measured ratio of the full slider's model calls
to the method's, and Wall Time Ratio (Wall in \cref{tab:main}) the ratio of their end-to-end times (\cref{app:timing}).
DS is the DreamSim distance to the full slider at the same strength, averaged over all frames and sliders, and Worst is
the largest DreamSim within a slider, averaged over sliders. PSNR, SSIM and LPIPS also compare with the full slider
(\cref{app:metrics}). LIQE~\cite{zhang2023liqe} is a reference-free image-quality score, computed with its official
test preprocessing. $\Delta$Artifact ($\Delta$Artif.; percentage points) is the share of judged frames that the VLM
judge flags for mixing artifacts minus that of the full slider, or minus that of \ours where the header or caption
says so. PQ is the judge's perceptual-quality rating on a 0--10 scale. Both come from Gemini 3.1 Pro
(\cref{app:metrics}). \Cref{tab:pie,tab:qwen,tab:ablation-full,tab:ablation-6x} and the per-setting tables
(\cref{app:tables}) use the second judge, Qwen3-VL-30B, and so do the \sDoF cells marked $^{q}$, because Gemini 3.1 Pro
is near chance on \sDoF (\cref{tab:judgeval}). In the tables that compare with \ours, DreamSim is printed
$\times10^{3}$.

\emph{Intervals and significance.} Unless stated otherwise, intervals are 95\% percentile intervals of a bootstrap over
sliders with 2000 resamples, paired across methods. In the tables that compare with \ours, $^{*}$ and $^{\circ}$ mark a
row that is significantly worse or better than \ours: the 95\% interval of the paired difference excludes 0.

\emph{Bold and underline} mark the best and second-best printed values of a column within a block. Reference rows (the
full slider, oracle placement), $^{\S}$ and $^{\dagger}$ rows, and \ours in a column that prints a difference to \ours
are not ranked (except in the $\Delta$Artif.\ columns of \cref{tab:ablation}). The speed-up columns (Speed-up, Compute
Ratio, and the Calls and Wall columns of \cref{tab:timing}), the Flicker and Temp.\ columns of \cref{tab:set-video},
and \cref{tab:qwen,tab:kf-where} are not ranked.

\emph{Marks on rows.} A baseline is \emph{matched} if it uses at most 15\% more model calls than \ours, compared on unrounded call
counts; $^{\S}$ marks
one that is not, and $^{\dagger}$ a configuration beyond its method's published presets or documented range
(\cref{app:baselines}). A row can carry both marks, as FreqCa and Spectrum on \sUB in \cref{tab:main,tab:main-full}.
$^{c}$: fewer steps with a calibrated noise schedule. $^{m}$: keyframe rows
matched to the calls of \ours by a mix of two keyframe counts (\cref{app:baselines}). The keyframe rows of
\cref{tab:qwen} are those of \cref{tab:main-full}, without the mark; elsewhere, unmarked keyframe rows use one
keyframe count per row. EigenCache prints
its speed-up in model calls and, in parentheses, the speed-up with its forecast steps charged by their measured time,
which is the one used for matching (\cref{app:calls}). Keyframes + RIFE uses the keyframes of the latent blend, and the
interpolator is not counted as a model call. --: not measured, not judged, or not applicable.

\begin{table*}[t]
\centering
\scriptsize
\setlength{\tabcolsep}{5pt}
\renewcommand{\arraystretch}{0.92}
\caption{\textbf{All columns of \cref{tab:main}} at the main speed-up of each setting (valid test sliders). Compute
Ratio: the full slider's model calls over the method's (measured speed-up); Wall Time Ratio: the full slider's
end-to-end time over the method's. The fidelity columns compare each frame with the full slider's frame at the same
strength: DS and Worst are the mean and worst-frame DreamSim. Quality: LIQE~\cite{zhang2023liqe} (\sVid: VBench Quality
Score~\cite{vbench}, $\times100$); $\Delta$Artifact: artifact rate minus the full slider's (percentage points); PQ:
perceptual quality (0--10). On \sFace, where both judges agree less with human labels, the human labels show the same
advantage of \ours as the judges, with a much smaller excess for the caches (\cref{app:judgeval}). All methods except $^{\S}$ rows are matched in model calls (at most 15\% more
than ours). $^{c}$Calibrated noise schedule. $^{m}$Matched to our number of calls by a mix of two keyframe counts per
setting. ``At matched calls'': \ours run with more calls, the number that LeMiCa uses. This row, the full slider and
$^{\dagger}$ and $^{\S}$ rows are not ranked. Marks: \cref{app:legend}.}
\label{tab:main-full}
\begin{tabular}{@{}lrr|cccc|ccc@{}}
\toprule
& Compute & Wall Time & \multicolumn{4}{c|}{Fidelity to the full slider} & \multicolumn{3}{c}{Quality} \\
Method & Ratio$\uparrow$ & Ratio$\uparrow$ & DS$\downarrow$ & Worst$\downarrow$ & PSNR$\uparrow$ & LPIPS$\downarrow$ & LIQE\,/\,VBench$\uparrow$ & $\Delta$Artifact$\downarrow$ & PQ$\uparrow$ \\
\rowsinput tables/rows_main.tex
\bottomrule
\end{tabular}
\end{table*}

\subsection{Wall-clock time and memory}
\label{app:walltime}
\Cref{tab:timing} reports end-to-end time on one A100 (protocol in \cref{app:timing}), as the median over five test
sliders per setting. At the main speed-up, \ours is 3.34--4.83$\times$ faster than the full slider end to end
(2.40$\times$ on \sUB) and at least as fast as every timed cache except FreqCa on \sFace, which uses 16\% fewer calls.
The fit itself adds little time: at the same calls, fewer steps, which runs no fit, is 2.47$\times$ faster than the
full slider against 2.40$\times$ for \ours on \sUB at $3\times$ (calibrated schedule), and 1.98$\times$ against
1.93$\times$ on \sDoF at $2\times$. End-to-end speed-ups stay
below the call speed-ups because part of the time does not scale with the calls; on \sUB at $1.5\times$, \ours reaches
1.37$\times$ and FreqCa 1.23$\times$. The peak GPU memory of \ours is at most 0.5\,GB above the full slider's at the main
speed-ups and at most 0.6\,GB at any speed-up. Since \ours decodes all frames after the last step, its first frame is
ready only shortly before the whole slider, whereas caches and fewer steps finish frames one at a time.

\def\tmedcell#1[#2]{#1}
\begin{table}[t]
\centering
\scriptsize
\setlength{\tabcolsep}{3pt}
\caption{\textbf{Wall-clock time on one A100}, median over five test sliders per setting (protocol: \cref{app:timing}).
Target, Calls: target and measured speed-up in model calls. Wall: end-to-end speed-up over the full slider, the median
over the five sliders of the ratio of the two times on each slider; on \sVid, whose timed sliders differ in length, it can
differ from the ratio of the median times. Time: end-to-end seconds per slider. First frame: seconds until the first frame is ready. Memory: peak GPU memory (GB).}
\label{tab:timing}
\resizebox{\linewidth}{!}{%
\begin{tabular}{@{}lccc>{\tmedcell}rrr@{}}
\toprule
Method & Target & Calls & Wall$\uparrow$ & \multicolumn{1}{r}{Time (s)} & First frame (s) & Memory \\
\rowsinput tables/rows_timing.tex
\bottomrule
\end{tabular}}
\end{table}

\subsection{Video quality}
\label{app:vq}
The video metrics of the main tables compare with the full slider; here we assess the videos on their own.
\Cref{tab:vq} reports the quality dimensions of the VBench benchmark~\cite{vbench}, PickScore~\cite{pickapic} (a learned
text--image preference score) and ViCLIP~\cite{internvid} text--video alignment on the \sVid test split. At $4\times$,
\ours stays within 0.35 points of the full slider on each of them, while LeMiCa loses motion (a lower dynamic degree).
VBench's Quality Score averages its seven quality dimensions after VBench's normalization, with the dynamic degree at
half weight (the Quality column, also in \cref{tab:main-full}). On this score at $4\times$, \ours stays within 0.15
points of the full slider and the two keyframe rows at matched calls within 0.2 points, while every cache loses more.

\begin{table*}[t]
\centering
\scriptsize
\setlength{\tabcolsep}{3.5pt}
\caption{\textbf{Video quality on the \sVid test split at the main speed-up} ($4\times$; \nvalVid{} valid sliders),
all reference-free and higher is better: the VBench dimensions (subject consistency, background consistency,
temporal flickering, motion smoothness, dynamic degree, aesthetic quality, imaging quality) and VBench's Quality Score
($\times100$), PickScore (text--image preference) and ViCLIP text--video alignment. Static outputs score high on
consistency, flickering and smoothness, so these columns should be read together with the dynamic degree (how much
the videos move), which is not ranked. $^{m}$: keyframe rows at matched calls, as in \cref{tab:main-full}. Marks:
\cref{app:legend}.}
\label{tab:vq}
\begin{tabular}{@{}lrcccccccccc@{}}
\toprule
Method & Speed-up & Subject & Backgr. & Temporal flickering & Smooth. & Dynamic & Aesth. & Imaging & Quality & PickScore & ViCLIP \\
\rowsinput tables/rows_vq_main.tex
\bottomrule
\end{tabular}
\end{table*}

\subsection{Second test set: PIE-Bench}
\label{app:pie}
To check that the results do not depend on the slider sets of the main settings, we also ran \sGe and \sUB on a second
test set: 380 edits from the PIE-Bench editing benchmark, disjoint from the development edits, each made into a slider
of $N{=}21$ strengths and filtered with the validity check of the main tables (\cref{app:valid}). \Cref{tab:pie} gives
the main speed-up of both settings, with judge columns from Qwen3-VL-30B (\cref{app:qwen}). \ours is the closest to the
full slider on \sGe. On \sUB the latent blend is closer, but its keyframe count uses more calls (a speed-up of 2.62
against 2.99$\times$ for \ours). \ours also has the highest quality rating among the accelerated rows in both settings, and it is flagged
least often on \sGe.
\begin{table*}[t]
\centering
\scriptsize
\setlength{\tabcolsep}{3.2pt}
\caption{\textbf{Second test set: PIE-Bench edits as sliders}, at the main speed-up of each setting (380 edits, valid sliders). The judge columns of this table come from Qwen3-VL-30B (\cref{app:qwen}) for every row: $\Delta$Artifact is the
artifact rate minus the full slider's (points) and PQ the quality score (0--10). The fidelity columns compare with the
full slider at the same strength (DS, Worst: mean and worst-frame DreamSim). Marks: \cref{app:legend}.}
\label{tab:pie}
\begin{tabular}{@{}lr|ccccc|cc@{}}
\toprule
& & \multicolumn{5}{c|}{Fidelity to the full slider} & \multicolumn{2}{c}{Qwen3-VL-30B judge} \\
Method & Speed-up & DS$\downarrow$ & Worst$\downarrow$ & PSNR$\uparrow$ & SSIM$\uparrow$ & LPIPS$\downarrow$ & $\Delta$Artifact$\downarrow$ & PQ$\uparrow$ \\
\rowsinput tables/rows_pie_main.tex
\bottomrule
\end{tabular}
\end{table*}

\subsection{Ablations and alternative designs}
\label{app:ablations}\label{app:moved}
\begin{table*}[t]
\centering
\scriptsize
\setlength{\tabcolsep}{3pt}
\caption{\textbf{Complete ablations at the main speed-ups} (valid test sliders; $6\times$: \cref{tab:ablation-6x}): one
component of \ours changed at a time at the same model calls (variants: \cref{app:ablvariants}). DS, Worst: mean and
worst-frame DreamSim to the full slider ($\times10^{3}$, lower is better); $\Delta$Artif.: artifact rate of the second
judge, Qwen3-VL-30B (\cref{app:qwen}), minus that of \ours (percentage points; positive: flagged more often than \ours);
\cref{tab:ablation} gives that of the primary judge, Gemini 3.1 Pro, on three settings.
$^{*}$, $^{\circ}$: significantly worse / better than \ours. The last group holds three of the alternative designs of
\cref{tab:alt}. --: not judged. Marks: \cref{app:legend}.}
\label{tab:ablation-full}
\textbf{(a)}\\[1pt]
\begin{tabular}{@{}lccc@{\hspace{10pt}}ccc@{\hspace{10pt}}ccc@{}}
\toprule
& \multicolumn{3}{c}{\sGe, $4\times$} & \multicolumn{3}{c}{\sGt, $4\times$} & \multicolumn{3}{c}{\sUB, $3\times$} \\
\cmidrule(lr){2-4}\cmidrule(lr){5-7}\cmidrule(l){8-10}
Variant & DS$\downarrow$ & Worst$\downarrow$ & $\Delta$Artif.$\downarrow$ & DS$\downarrow$ & Worst$\downarrow$ & $\Delta$Artif.$\downarrow$ & DS$\downarrow$ & Worst$\downarrow$ & $\Delta$Artif.$\downarrow$ \\
\midrule
\rowsinput tables/rows_ablation_full.tex
\bottomrule
\end{tabular}\\[4pt]
\textbf{(b)}\\[1pt]
\begin{tabular}{@{}lccc@{\hspace{10pt}}ccc@{\hspace{10pt}}ccc@{}}
\toprule
& \multicolumn{3}{c}{\sDoF, $4\times$} & \multicolumn{3}{c}{\sFace, $5\times$} & \multicolumn{3}{c}{\sVid, $4\times$} \\
\cmidrule(lr){2-4}\cmidrule(lr){5-7}\cmidrule(l){8-10}
Variant & DS$\downarrow$ & Worst$\downarrow$ & $\Delta$Artif.$\downarrow$ & DS$\downarrow$ & Worst$\downarrow$ & $\Delta$Artif.$\downarrow$ & DS$\downarrow$ & Worst$\downarrow$ & $\Delta$Artif.$\downarrow$ \\
\midrule
\rowsinput tables/rows_ablation_full_b.tex
\bottomrule
\end{tabular}
\end{table*}

\begin{table*}[t]
\begin{minipage}[t]{0.485\textwidth}\renewenvironment{table}[1][]{}{}\begin{table}[t]
\centering
\scriptsize
\setlength{\tabcolsep}{1.8pt}
\caption{\textbf{Ablations at $6\times$}: as \cref{tab:ablation-full}, on \sDoF and \sVid (valid test sliders);
DS, Worst: $\times10^{3}$; $\Delta$Artif.: second judge, Qwen3-VL-30B (\cref{app:qwen}), minus \ours (points). The fixed kernel is tuned on development sliders at this speed-up.}
\label{tab:ablation-6x}
\begin{tabular}{@{}lccc@{\hspace{4pt}}ccc@{}}
\toprule
& \multicolumn{3}{c}{\sDoF, $6\times$} & \multicolumn{3}{c}{\sVid, $6\times$} \\
\cmidrule(lr){2-4}\cmidrule(l){5-7}
Variant & DS$\downarrow$ & Worst$\downarrow$ & $\Delta$Artif.$\downarrow$ & DS$\downarrow$ & Worst$\downarrow$ & $\Delta$Artif.$\downarrow$ \\
\midrule
\rowsinput tables/rows_ablation6.tex
\bottomrule
\end{tabular}
\end{table}
\end{minipage}\hfill
\begin{minipage}[t]{0.485\textwidth}\renewenvironment{table}[1][]{}{}\begin{table}[t]
\centering
\scriptsize
\setlength{\tabcolsep}{4.0pt}
\caption{\textbf{Alternative designs}: one choice of \ours replaced at a time, at the same model calls (designs:
\cref{app:reverse}). First row: mean DreamSim of \ours to the full slider ($\times10^{3}$); other rows: the variant's
DreamSim minus that of \ours (negative: closer to the full slider than \ours). $^{*}$, $^{\circ}$: significantly worse /
better than \ours. Last row: share of the oracle's improvement over uniform placement that \ours achieves. Marks:
\cref{app:legend}.}
\label{tab:alt}
\begin{tabular}{@{}lccc@{}}
\toprule
\rowsinput tables/rows_alt.tex
\bottomrule
\end{tabular}
\end{table}
\end{minipage}
\end{table*}
This subsection completes \cref{sec:ablations}. An \emph{ablation} removes or simplifies one component
of \ours, and an \emph{alternative design} replaces one choice by a more elaborate one; both run at the same model calls
as \ours.

\paragraph{Ablation variants.}\phantomsection\label{app:ablvariants} \Cref{tab:ablation-full} extends \cref{tab:ablation} to the main
speed-up of every setting, and \cref{tab:ablation-6x} adds $6\times$ on \sVid and \sDoF. The $\Delta$Artif.\ column
of \cref{tab:ablation} comes from the primary judge, which rates the ablations only on those three settings;
\cref{tab:ablation-full,tab:ablation-6x} instead give the $\Delta$Artif.\ of the second judge in every setting, so their
values differ from those of \cref{tab:ablation}. The second judge did not rate rotation on \sFace, and rotation was run
only at the main speed-ups. Each variant changes one component and keeps the others. \emph{Placement}: uniform placement computes the same
evenly spaced frames at every step. Rotation computes the interior frames in a fixed cyclic order, as
GeoCache~\cite{geocache2026} rotates its anchor views, so that the computed set shifts from step to step independently
of the slider. \emph{Fill}: linear interpolation in $u$ of the denoised estimates of the neighboring computed frames (on
\sFace, within triangles of computed grid points), or a copy of the nearest computed frame. \emph{Field components}:
the normalized strength instead of the warped coordinates (no warp), or a field over the current step only ($W{=}0$, no
temporal window). \emph{Alternative designs}: three options of the method (\cref{app:method}); the fixed kernel is
chosen on development sliders at the same speed-up.

\paragraph{Ablation results.} Both simpler fills are significantly worse in DreamSim in every setting. Uniform
placement, removing the warp and removing the temporal window are each worse in DreamSim or in its worst frame in five
of the six settings. Copying the nearest computed frame has the highest DreamSim of all variants at the main speed-up of
every setting. Neither judge, however, flags it significantly more often than the default, because a copied frame is a
clean image, only at the wrong strength; this is one reason we report DreamSim alongside the judge.

\paragraph{Alternative designs.}\phantomsection\label{app:reverse} \Cref{tab:alt} replaces one choice of \ours at a time by a more
elaborate alternative at the same model calls. It also lists three options of the method (\cref{app:method}): a kernel
fixed on development sliders instead of REML, a second placement round per step, and the field on the denoised
estimates. The step-budget rows change how the calls are spread over the steps, which is flat in \ours (\cref{eq:a-budget}). The
early-step-heavy budget moves calls to the first steps (on \sGe, 7, 7, 5, 5, 4, 4, 4, 4 instead of 5 per step), and the
late-step-heavy budget reverses this order. The error-driven budget makes the calls of a step proportional to the
square root of a per-step error measured on development sliders. The per-channel and per-region fields fit a separate
field, and hence separate fill weights, for each of the 16 latent channels or for each block of a $4{\times}4$ spatial
grid. The kernel rows use a single strength-kernel family, Mat\'ern-5/2 or the squared exponential, instead of choosing
among the three of \eqref{eq:a-kernels}, and the time-window row uses $W{=}4$ instead of 2. The spline fill interpolates the
step's computed velocities in $u$ (monotone cubic; on \sFace, on a triangulation), without the window. Maximum-variance
placement adds the frame with the largest posterior variance, without the weights $\gamma$. The oracle, a reference
rather than a method, runs the network on every frame before each step, without counting these calls, and greedily
picks the frames that minimize the true error of the fill.

In \cref{tab:alt}, five alternatives have a lower mean DreamSim than \ours in all three settings, by at most
$1.2\times10^{-3}$: the fixed kernel, significantly on \sGe and \sVid, the per-region field, significantly on \sFace
and \sVid, and the per-channel field, the Mat\'ern-5/2 kernel and two placement rounds, in no setting significantly. On
\sUB and \sDoF, however, the fixed kernel is significantly farther from the full slider than \ours
(\cref{tab:ablation-full}). The early-step-heavy budget is significantly better on \sFace, and the field on the denoised
estimates is significantly better on \sGe but worse on \sFace. The late-step-heavy and error-driven budgets are
significantly worse on \sGe and \sVid, maximum-variance placement on \sVid, and the spline fill in all three settings.
None of the three options (all six settings: \cref{tab:ablation-full}) and none of the alternatives is significantly
better than \ours in every setting. The oracle is significantly better than \ours only on \sFace, and adaptive placement
captures 0.88 and 0.92 of its gain over uniform placement on \sGe and \sFace. On \sVid, neither placement is better than uniform: even with knowledge of the full
slider, there is little for a placement to adapt to.

\subsection{Per-setting tables}
\label{app:tables}
\paragraph{Full test tables.} \Cref{tab:set-l8,tab:set-g24,tab:set-ub,tab:set-dof,tab:set-faces,tab:set-video} give
every metric for every setting and speed-up on the valid sliders. Their keyframe rows use a single keyframe count, which
can use more calls than \ours (\cref{app:baselines}); with the calls matched, as in \cref{tab:main-full}, \ours has a
lower mean DreamSim than both keyframe rows there in all settings but \sVid. The comparison does not depend on
the validity check: among \ours, the best matched baseline and keyframes + RIFE with the keyframe count of the
per-setting tables, the method with the lowest mean DreamSim on all test sliders is the same as on the valid sliders at
every speed-up of every setting (\cref{tab:all-summary}), and so is the order of \ours and the call-matched latent blend
of \cref{tab:main} on \sUB{} at $3\times$ and on \sDoF{} and \sVid{} at $4\times$.

\paragraph{Trained interpolator.}\phantomsection\label{app:trained} The tables also include, at every speed-up, the keyframes of the
latent blend filled in by the trained video-frame interpolator RIFE~\cite{huang2022rife}. In DreamSim, \ours is closer
to the full slider than RIFE at every speed-up on \sGe, \sGt and \sFace and at $4$ and $6\times$ on \sDoF; on \sVid, as
with the blends, RIFE is closer.

\begin{table*}[t]
\centering
\scriptsize
\setlength{\tabcolsep}{3pt}
\caption{\textbf{Valid sliders and all test sliders}: mean DreamSim of \ours, of the best matched baseline (--: none) and
of keyframes + RIFE at every speed-up. Keyframes + RIFE uses one keyframe count per row, that of the per-setting tables
(\cref{app:tables}); on \sUB{} at $3\times$ and on \sDoF{} and \sVid{} at $4\times$, this count uses 11--14\% more calls
than \ours. The call-matched mix of two counts in \cref{tab:main,tab:main-full} cannot be formed on all sliders, since
the lower count was rendered with RIFE only for the valid sliders. In every row the lowest mean belongs to the same method (\ours, the baseline or
keyframes + RIFE) on all sliders as on the valid sliders. Unlike the other tables, bold / underline mark the lowest /
second-lowest of the three methods in each row, separately for the valid sliders and for all sliders.}
\label{tab:all-summary}\label{tab:all-ub}
\begin{tabular}{@{}ll|ccc|ccc@{}}
\toprule
& & \multicolumn{3}{c|}{Valid sliders} & \multicolumn{3}{c}{All sliders} \\
Speed-up & Best matched baseline & \oursrow & Baseline & RIFE & \oursrow & Baseline & RIFE \\
\rowsinput tables/rows_all_summary.tex
\bottomrule
\end{tabular}
\end{table*}
\newcommand{\setqwen}{Speed-up: measured, in model calls. $\Delta$Artif.: from the second judge, Qwen3-VL-30B (\cref{app:qwen}).
Other columns and marks: \cref{app:legend}.}
\newcommand{\sethead}{Method & Speed-up & DS$\downarrow$ & Worst$\downarrow$ & PSNR$\uparrow$ & SSIM$\uparrow$ & LPIPS$\downarrow$ & LIQE$\uparrow$}
\newcommand{\settable}[3]{%
\begin{table*}[t]
\centering
\scriptsize
\setlength{\tabcolsep}{3.2pt}
\caption{#2}
#1
\begin{tabular}{@{}lr|ccccc|c|c@{}}
\toprule
& & \multicolumn{5}{c|}{Fidelity to the full slider} & & \\
\sethead & $\Delta$Artif.$\downarrow$ \\
\rowsinput #3
\bottomrule
\end{tabular}
\end{table*}}
\settable{\label{tab:set-l8}\label{tab:main-ub}\label{tab:trained}}{\textbf{\sGe, test split, valid sliders} (\nvalGe{} of \nallGe), by speed-up. Keyframe rows: one keyframe count ($K=11$, $5$, $3$ at $2$, $4$, $6\times$). \setqwen{}}{tables/rows_set_l8.tex}
\settable{\label{tab:set-g24}}{\textbf{\sGt, test split, valid sliders} (\nvalGt{} of \nallGt), by speed-up. Keyframe rows: one keyframe count ($K=11$, $5$, $3$ at $2$, $4$, $6\times$). \setqwen{}}{tables/rows_set_grag24.tex}
\settable{\label{tab:set-ub}\label{tab:edit4}}{\textbf{\sUB, test split, valid sliders} (\nvalUB{} of \nallUB), by speed-up. Fewer steps (calibrated): a calibrated noise schedule ($^{c}$ in \cref{tab:main-full}). Keyframe rows: one keyframe count ($K=16$, $8$ at $1.5$, $3\times$), not the call-matched mix$^{m}$ of \cref{tab:main-full}. \setqwen{}}{tables/rows_set_ub.tex}
\settable{\label{tab:set-dof}\label{tab:main-bokeh}\label{tab:all-bokeh}}{\textbf{\sDoF, test split, valid sliders} (\nvalDoF{} of \nallDoF), by speed-up. MagCache, TeaCache and TaylorSeer reach $4$ and $6\times$ only beyond their documented ranges ($^{\dagger}$ rows). Keyframe rows: one keyframe count ($K=11$, $5$, $2$ at $2$, $4$, $6\times$), not the call-matched mix$^{m}$ of \cref{tab:main-full}. \setqwen{}}{tables/rows_set_dof.tex}
\settable{\label{tab:set-faces}\label{tab:faces}}{\textbf{\sFace, test split, valid grids} (\nvalFace{} of \nallFace), by speed-up; speed-up per grid of 1200 full-slider calls. Keyframe rows: one keyframe grid ($6{\times}6$, $5{\times}4$, $3{\times}3$ at $3$, $5$, $10\times$). \setqwen{}}{tables/rows_set_faces.tex}
\begin{table*}[t]
\centering
\scriptsize
\setlength{\tabcolsep}{3.0pt}
\caption{\textbf{\sVid, test split, valid sliders} (\nvalVid{} of \nallVid), by speed-up. Flicker: second difference across strength; Temp.: DreamSim between consecutive video frames (not ranked: a blurred row flickers less). Keyframe rows: one keyframe count ($K=11$, $6$, $4$ at $2$, $4$, $6\times$), not the call-matched mix$^{m}$ of \cref{tab:main-full}. --: not scored. \setqwen{}}
\label{tab:set-video}\label{tab:td}
\begin{tabular}{@{}lr|ccccc|ccc|c@{}}
\toprule
& & \multicolumn{5}{c|}{Fidelity to the full slider} & \multicolumn{3}{c|}{Reference-free} & \\
\sethead & Flicker$\downarrow$ & Temp. & $\Delta$Artif.$\downarrow$ \\
\rowsinput tables/rows_set_video.tex
\bottomrule
\end{tabular}
\end{table*}

\paragraph{Interior frames.} The DreamSim means include the endpoints (corners on \sFace), which \ours always computes.
Without them, the order of the methods at the main speed-up is unchanged, and the best matched cache's error is
3.0--24$\times$ that of \ours on interior frames, against 3.5--27$\times$ on all frames (in the five settings in which a
cache reaches the main speed-up).

\paragraph{EigenCache.} EigenCache is the method closest to ours (\cref{sec:related}), so we report
its result separately. With its forecast steps charged by their measured time (\cref{app:calls}), EigenCache is within
the call band only on \sGe at $2\times$, where its DreamSim error is 8$\times$ that of \ours. Elsewhere it uses more
calls than the call band allows ($^{\S}$ rows) and still has a much larger error than \ours: about 12--14$\times$ on \sUB
($1.5\times$), \sDoF ($2\times$) and \sFace ($3\times$).

\clearpage %
\makeatletter\global\@colroom\@colht\global\vsize\@colht\makeatother
\section{Analyses}
\label{app:analyses}
This section analyzes how well a skipped frame can be predicted from different sources (\cref{app:field}), how the
advantage of \ours changes with the number of frames (\cref{app:densitymore}), where \ours places its model calls
(\cref{app:callmaps}), how the artifacts of keyframe blending relate to motion between keyframes (\cref{app:kfwhere}),
and how consistent video sliders are across strength (\cref{app:vc}).

\subsection{Predicting a skipped frame}
\label{app:field}
\begin{figure*}[t]
\centering
\includegraphics[width=0.7\linewidth]{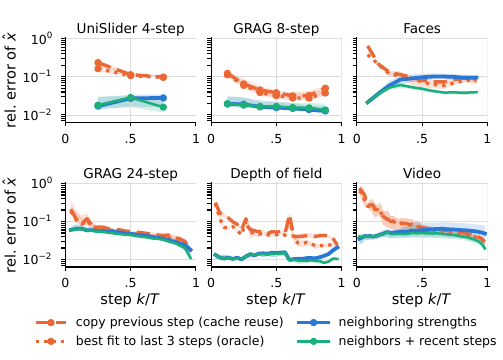}
\caption{\textbf{Predicting a skipped frame}: median relative error of the denoised estimate $\hat x$ at each denoising
step when the frame's velocity is forecast from its own past (a copy of the previous step, or the oracle fit of its last three steps to the true value), from
the neighboring strengths, or from both. Neighbors plus recent steps are below the frame's own past at every step of every setting and give the lowest
error, or one within the bands of neighbors alone (at most steps on \sGe and \sUB). Bands: 95\%
bootstrap intervals.}
\label{fig:field}
\end{figure*}

\Cref{fig:field} compares three sources of information for the velocity of a frame that is not computed at a step: the
frame's own earlier steps, which is all that a step cache can use, its neighboring strengths at the same step, and both,
as in \ours. On two development sliders per setting, we compute every frame at every step, hold out every other
strength, and forecast the held-out frames. Per held-out frame and step, neighbors together with recent steps lower the forecast error by a median factor of
1.3--7.9 compared with copying the previous step, and of 1.2--7.3 compared with an oracle that fits the best linear
combination of the last three steps to the true velocity (medians of the per-frame ratios in each setting).

\paragraph{Details of \cref{fig:smooth}.} \Cref{fig:smooth} uses the velocities of 8 development
sliders per setting. In panel B, the change between two velocities $v$ and $v'$ ($v'$ at the lower strength or the
earlier step) is $\|v-v'\|_1/\|v'\|_1$ on a fixed subset of 2048 latent elements, summarized by its median over cells.
Panel C removes at each step the least-squares line in $u$ fitted over all strengths and correlates the remaining
velocities across pairs of strengths at each distance; removing the line makes the correlation negative at large
distances.

\subsection{Slider density}
\label{app:densitymore}
\begin{figure}[hbt]
\centering
\includegraphics{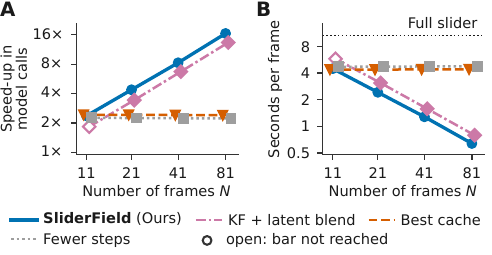}
\caption{\textbf{Speed-up against the number of frames} (\sGe, 60 of its test sliders): the best configuration of each method
that reaches the bar of a mean DreamSim $\le .01$ on the frames between the endpoints. \textbf{A}:~Speed-up in model calls. \textbf{B}:~Estimated seconds per frame
on one A100: \ours falls from 4.5 to 0.64\,s (full slider: 10.6\,s).}
\label{fig:density}
\end{figure}
This subsection details the density analysis of \cref{sec:ablations} (\cref{fig:density}). With more frames between the
same endpoints, neighboring frames are more alike, so a method that shares computation across strengths can skip more
calls. We render the same 60 test sliders of \sGe with different numbers of frames $N$ and measure, for each $N$, the
largest speed-up at which \ours and the keyframe latent blend still meet a quality threshold, a maximum mean DreamSim to
the full slider on the interior frames. \Cref{fig:density} uses the threshold $\le .01$; we also evaluate $\le .005$,
$.0075$ and $.02$. The stricter the threshold, the larger the lead of \ours: from 21 frames on, it meets the threshold
at 1.36--1.37$\times$ the blend's speed-up at $\le .005$, 1.30--1.35$\times$ at $\le .0075$, 1.23--1.28$\times$ at
$\le .01$ and at most 1.07$\times$ at $\le .02$. At the strictest threshold, as $N$ grows from 11 to 21, 41 and 81
frames, the speed-up of \ours grows from 1.81 to 2.82, 5.17 and 10.20$\times$, and that of the blend from under
1.83$\times$ (its slowest configuration) to 2.08, 3.81 and 7.43$\times$. The best cache stays below 2$\times$ and fewer
steps at about 1.8$\times$. The seconds per frame of \cref{fig:density}B are estimated from the time per model call on one A100
(a linear fit over 45 timed renders of \sGe at $N{=}21$), excluding the per-slider setup that all methods share.

\subsection{Placement of model calls}
\label{app:callmaps}
\ours chooses the frames to compute from the fitted field. \Cref{tab:callmaps} tests whether it concentrates its calls
where the given slider changes, beyond what a fixed pattern would achieve. It correlates $f_j$, the share of denoising
steps at which frame $j$ is computed, with $g_j$, the local change of the full slider at $j$ (mean DreamSim between
adjacent frames; CLIP-B on \sDoF). As the score of a fixed pattern, it also correlates $f_j$ with the change profile of
another slider of the same setting. On \sUB at $3\times$, \sGe and \sGt at $4\times$ and \sDoF at $2\times$, the
correlation with the slider's own change exceeds that with another slider's by $+.08$ to $+.14$ (intervals excluding
0), and the fastest-changing fifth of the frames receives 1.3--1.5$\times$ the mean calls. Uniform and random
placement score about 0. The effect weakens as the budget shrinks, since the endpoints, computed at every step, take a
growing share of the calls (2 of the 2.4 frames per step on \sDoF at $6\times$), and it is weak on \sVid at $4$ and
$6\times$, whose sliders change evenly.

\begin{table*}[t]
\centering
\scriptsize
\setlength{\tabcolsep}{2.6pt}
\caption{\textbf{Placement of \ours} (valid test sliders, as in \cref{fig:placement}B), with uniform and
random placement at the same number of frames per step as controls (random: the endpoints and interior frames drawn at
random at each step). Frames / step: mean number of frames computed per step, out of $N$. $\rho$ own / other: Spearman rank correlation, over the interior
frames, between the share of steps at which a frame is computed and the local change of the full slider, computed on the
same slider (own) or on another slider of the same setting (other). Top fifth: mean calls of the fastest-changing fifth of
the frames divided by the mean calls of all frames.}
\label{tab:callmaps}
\begin{tabular}{@{}llllcccc@{}}
\toprule
Setting & Speed-up & Placement & Frames / step & $\rho$ own [95\%] & $\rho$ other & own $-$ other [95\%] & Top fifth \\
\midrule
\rowsinput tables/rows_callmaps.tex
\bottomrule
\end{tabular}
\end{table*}

\subsection{Keyframe blending and motion}
\label{app:kfwhere}
Keyframe blending fills each frame from the two keyframes around it, so its artifacts should concentrate where the
content changes most between two keyframes. \Cref{tab:kf-where} splits the keyframe intervals (the strength ranges
between neighboring keyframes) by how much the full slider moves between their two keyframes. Motion is measured as the
Farneb\"ack optical-flow magnitude normalized by the image diagonal, and the split is at its median over the intervals
of the five one-attribute settings. The artifacts of the blends concentrate in the high-motion intervals: on \sGe, \sGt and
\sUB, their excess artifact rate over the full slider is within 3 points in the low-motion intervals and 15 to 30
points in the high-motion ones; on \sVid, where the video itself moves and most intervals are high-motion, the two
groups do not differ significantly. Pooled over \sGe, \sGt, \sUB and \sVid, the four settings judged by Gemini 3.1 Pro (\sDoF is left out, since this
judge is near chance there), the high-minus-low difference of the blends is $+16.8$ $[+10.2,+21.8]$ points. In the
high-motion intervals, the excess of \ours stays far below that of the blends on \sGe and \sGt and is about half of
theirs on \sUB and a quarter on \sFace. Pooled over the
same four settings, its high-minus-low difference is $+4.1$ $[-1.3,+8.4]$ points.
\begin{table*}[t]
\centering
\scriptsize
\setlength{\tabcolsep}{5pt}
\caption{\textbf{Keyframe blending and motion between keyframes} (valid test sliders, main speed-up). A keyframe
interval is the range of strengths between two neighboring keyframes; the intervals are split by how much the full
slider moves between their two keyframes (low / high motion). Judged: judged frames in the low / high intervals.
$\Delta$Artifact: artifact rate minus the full slider's on the judged frames in these intervals (points); DS: DreamSim
of the blends to the full slider ($\times10^{3}$). Details: \cref{app:kfwhere}.}
\label{tab:kf-where}
\begin{tabular}{@{}lc|ccc|cc|ccc@{}}
\toprule
& Judged & \multicolumn{3}{c|}{Blends, $\Delta$Artifact$\downarrow$} & \multicolumn{2}{c|}{Blends, DS$\downarrow$} & \multicolumn{3}{c}{\oursrow, $\Delta$Artifact$\downarrow$} \\
Setting & low / high & low & high & high $-$ low [95\%] & low & high & low & high & high $-$ low [95\%] \\
\midrule
\rowsinput tables/rows_kf_where.tex
\bottomrule
\end{tabular}\\[2pt]
{\scriptsize $^{a}$On \sFace, the intervals are the edges between neighboring keyframes of the keyframe grid. $^{b}$Mean of the within-setting differences, weighted by judged frames,
over \sGe, \sGt, \sUB and \sVid for both the blends and \ours. --: fewer than 10 judged frames, or not reported (\sDoF, where Gemini 3.1 Pro is near chance,
\cref{tab:judgeval}).}
\end{table*}

\subsection{Consistency across strength}
\label{app:vc}
\begin{figure*}[t]
\centering
\includegraphics[width=\linewidth]{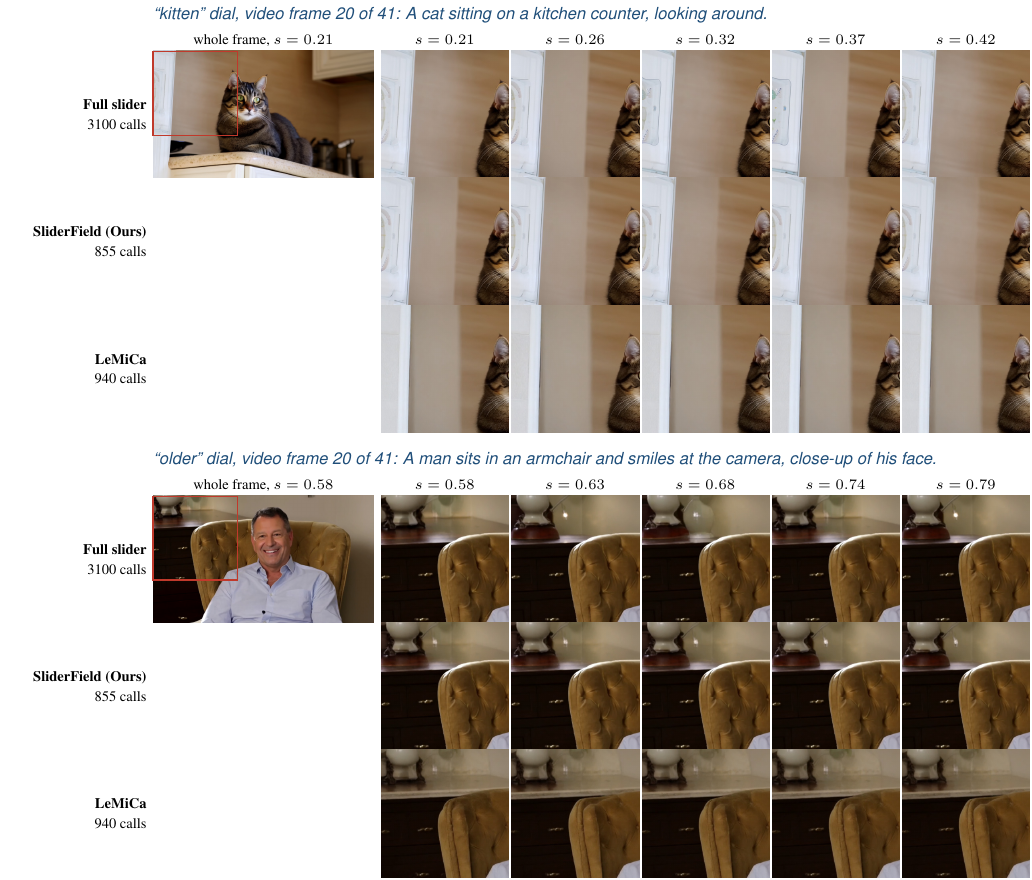}
\caption{\textbf{Background along strength on two \sVid test sliders} at $4\times$ fewer model calls ($3.70\times$
measured), at one video frame. Rows: the full slider, \ours and LeMiCa, the best matched cache. Right of the whole
frame: a background crop at five consecutive strengths. The full slider redraws the background between strengths, and
\ours keeps it nearly fixed. LeMiCa changes it more than \ours and also alters the content: in the lower example, it
replaces the button-tufted upholstery of the armchair with vertical pleats.}
\label{fig:vc}
\end{figure*}

\paragraph{Video consistency.} A slider should change the controlled attribute and leave the rest of the content in
place. In a \sVid slider, however, the full model also redraws content that is unrelated to the attribute from one
strength to the next, and \ours (\cref{fig:vc}) and the keyframe blends redraw much less. To measure this, we take the
mean absolute pixel change between neighboring strengths (pixels in $[0,1]$, reported $\times10^{-3}$), averaged over
the 19 pairs of neighboring strengths and all video frames of the \vidAppN{} valid appearance sliders, separately
outside the subject mask (background) and inside it (subject). Motion dials are excluded because the subject moves in
them.

The background change is 6.8 for the full slider and 3.9, 2.7 and 2.3 for \ours at $2$, $4$ and $6\times$, lower than
for the full slider on every slider. The keyframe blends share this property at $4\times$ (2.8 for the latent and 2.4
for the pixel blend), whereas the caches have 4.6 to 10.6, and Spectrum and DiCache are above the full slider. The
change on the subject falls by a similar share (from 10.3 to 5.2 at $4\times$), so \ours redraws less overall rather
than freezing the background behind a changing subject. A low change between neighboring strengths is not sufficient on
its own, since a cross-fade between the two endpoints would score lowest (1.1 in the background). We therefore also
measure the change on the subject between the two endpoints of the slider. \ours keeps it at the full slider's 2.5,
since its endpoints are the same renders, whereas every cache with less background change than the full slider reduces
it (1.7 to 2.1). Across strength (\cref{tab:set-video}), the flicker of \ours is also lower than the full slider's at
all three speed-ups (.004--.008 against .015). \Cref{fig:vc} also shows that a cache can alter the content itself:
LeMiCa changes the texture of the armchair.

\section{Additional qualitative results}
\label{app:qual}

\subsection{Three-attribute sliders}
\label{app:3d}
\begin{figure*}[p]
\centering
{\small (a) Surprised $\times$ gray hair $\times$ chubby cheeks}\\[2pt]
\includegraphics[width=0.88\textwidth]{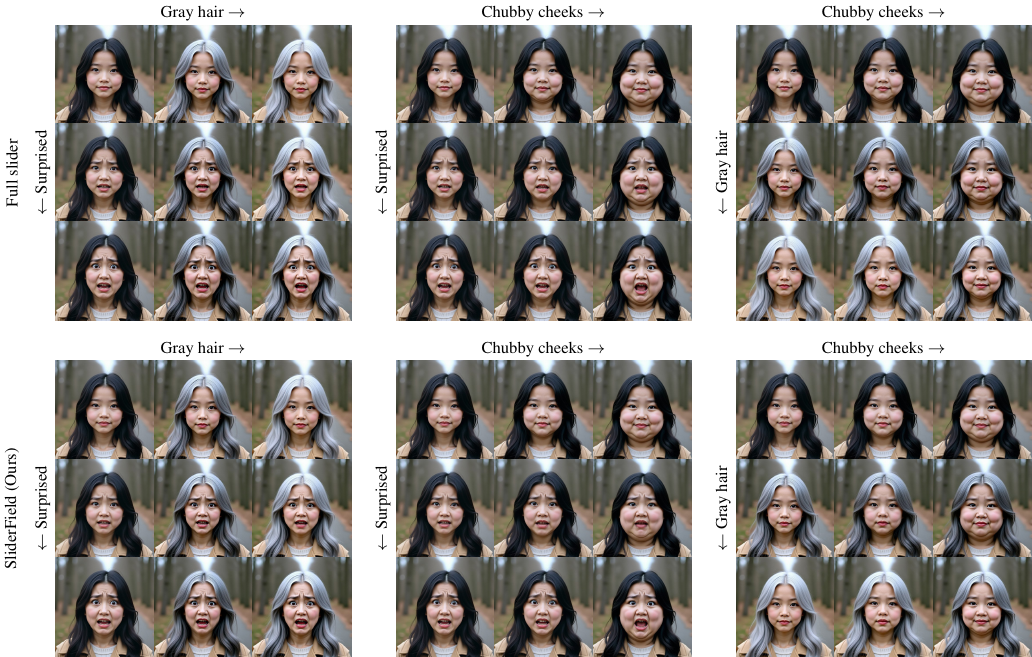}\\[6pt]
{\small (b) Smile $\times$ gray hair $\times$ short hair}\\[2pt]
\includegraphics[width=0.88\textwidth]{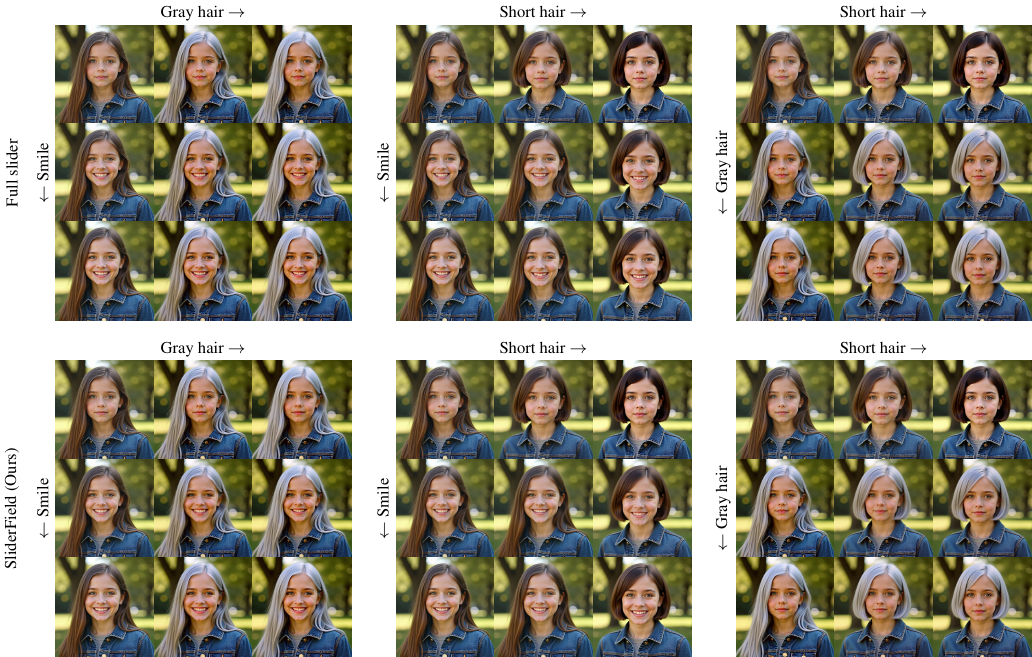}
\caption{\textbf{Two three-attribute sliders at $10\times$ fewer model calls.} \ours applied to two $8{\times}8{\times}8$
cubes, each of one development face (SliderEdit on FLUX.1-Kontext, 12 steps). Each panel is one
pair of attributes at strength indices 0, 4 and 7 of 0--7 (rows: first attribute; columns: second),
with the third attribute at index 0, its lowest strength. In (a) and (b), the upper block is the full slider and the lower block \ours.}
\label{fig:3d}
\end{figure*}

Nothing in \ours is specific to one or two strength axes: the field, the warp and the placement apply to any number
$d$ of axes. \Cref{fig:3d} applies it with $d=3$ to two $8{\times}8{\times}8$ face cubes, \ie grids of 512
strength points over three attributes, each on one development face (SliderEdit on FLUX.1-Kontext, 12 steps). Each cube takes 612
model calls instead of 6144 ($10\times$); the denoising time is about 610\,s instead of 6070\,s on the same GPU model
($9.95\times$). The 8 corners are computed at every step and are identical to those of the full cube, and 238
(a) and 246 (b) of the 512 points never receive a model call: their outputs come entirely from the field. Over all 512 points, DreamSim to the full cube has mean .005 and .012
(median .003 and .004, maximum .044 and .192). In (b), short hair is limited to .75 of its strength range, because at
full strength the edit also bleaches the hair.

\subsection{Comparison gallery}
\label{app:gallery}
\begin{figure*}[p]
\centering
\includegraphics[width=\textwidth]{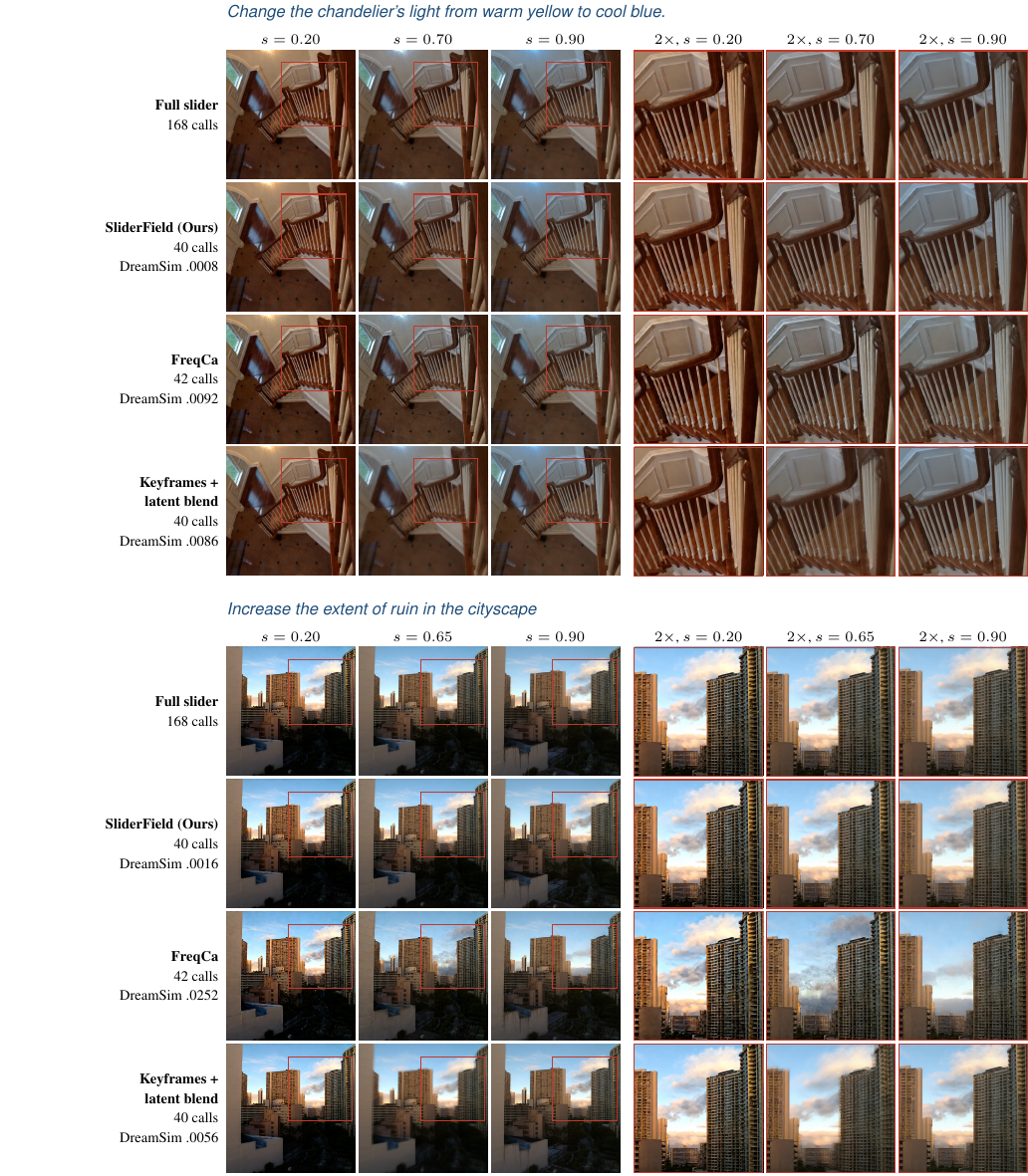}
\caption{\textbf{\sGe at $4\times$ fewer model calls.} Two test sliders. Rows: the full slider, \ours, FreqCa
and keyframes + latent blend ($K=5$), with model calls and mean DreamSim to the full slider (calls per slider: 168 / 40 / 42 / 40). Left: three strengths; right: $2\times$ zoom of the red box at the same strengths. The latent
blend shows doubled, see-through balusters (top, $s=0.70$) and see-through towers (bottom, $s=0.65$); FreqCa breaks up the
clouds (bottom, $s=0.65$).}
\label{fig:gal_l8}
\end{figure*}

\begin{figure*}[p]
\centering
\includegraphics[width=\textwidth]{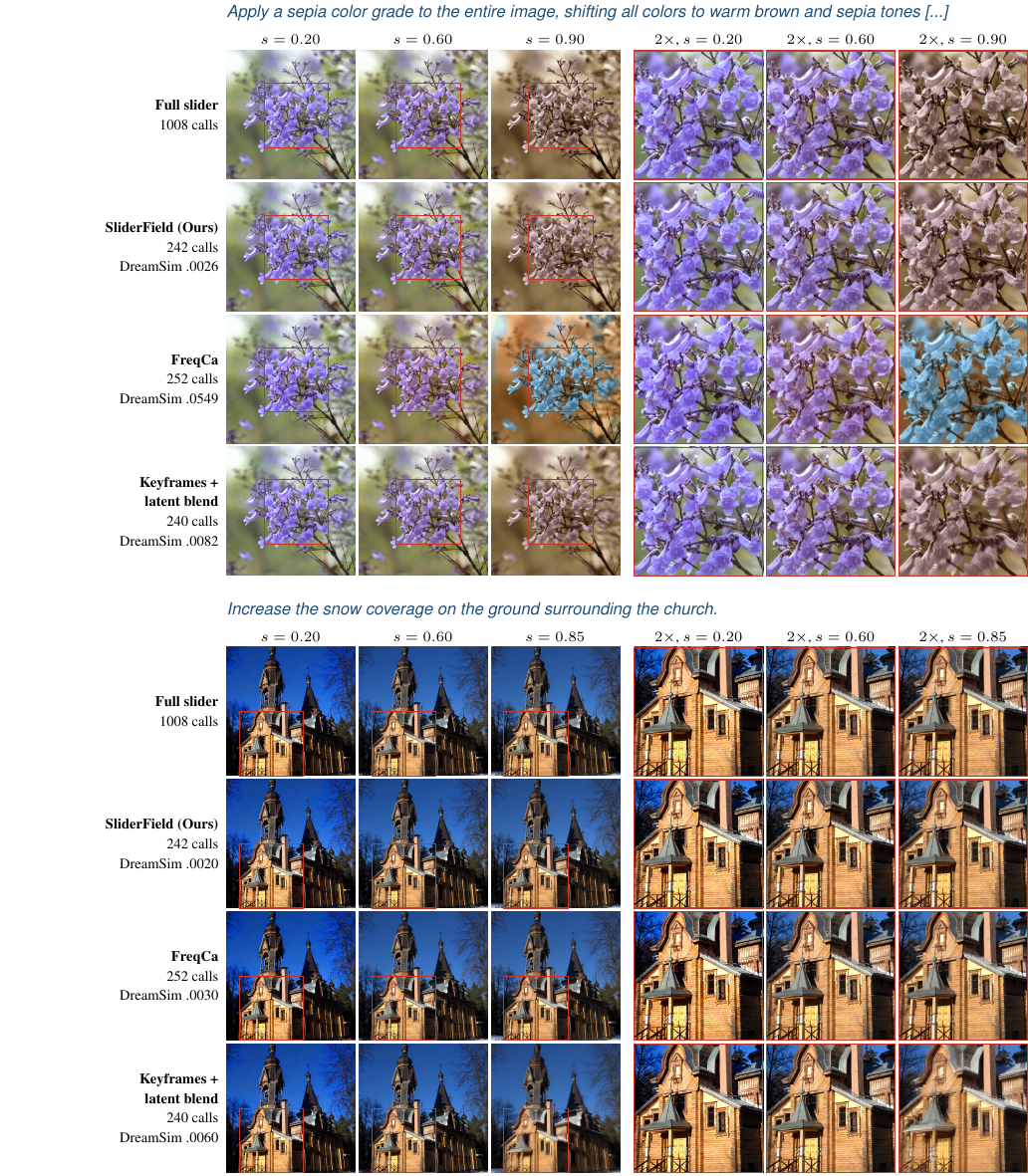}
\caption{\textbf{\sGt at $4\times$ fewer model calls.} Two test sliders. Rows: the full slider, \ours, FreqCa
and keyframes + latent blend ($K=5$), with model calls and mean DreamSim to the full slider (calls per slider: 1008 / 242 / 252 / 240; steps with classifier-free
guidance count two calls). Left: three strengths; right: $2\times$ zoom of the red box at the same strengths. FreqCa turns the flowers blue and the background orange (top, $s=0.90$); the
latent blend superimposes a pale copy of the porch roof (bottom, $s=0.85$).}
\label{fig:gal_g24}
\end{figure*}

\begin{figure*}[p]
\centering
\includegraphics[width=\textwidth]{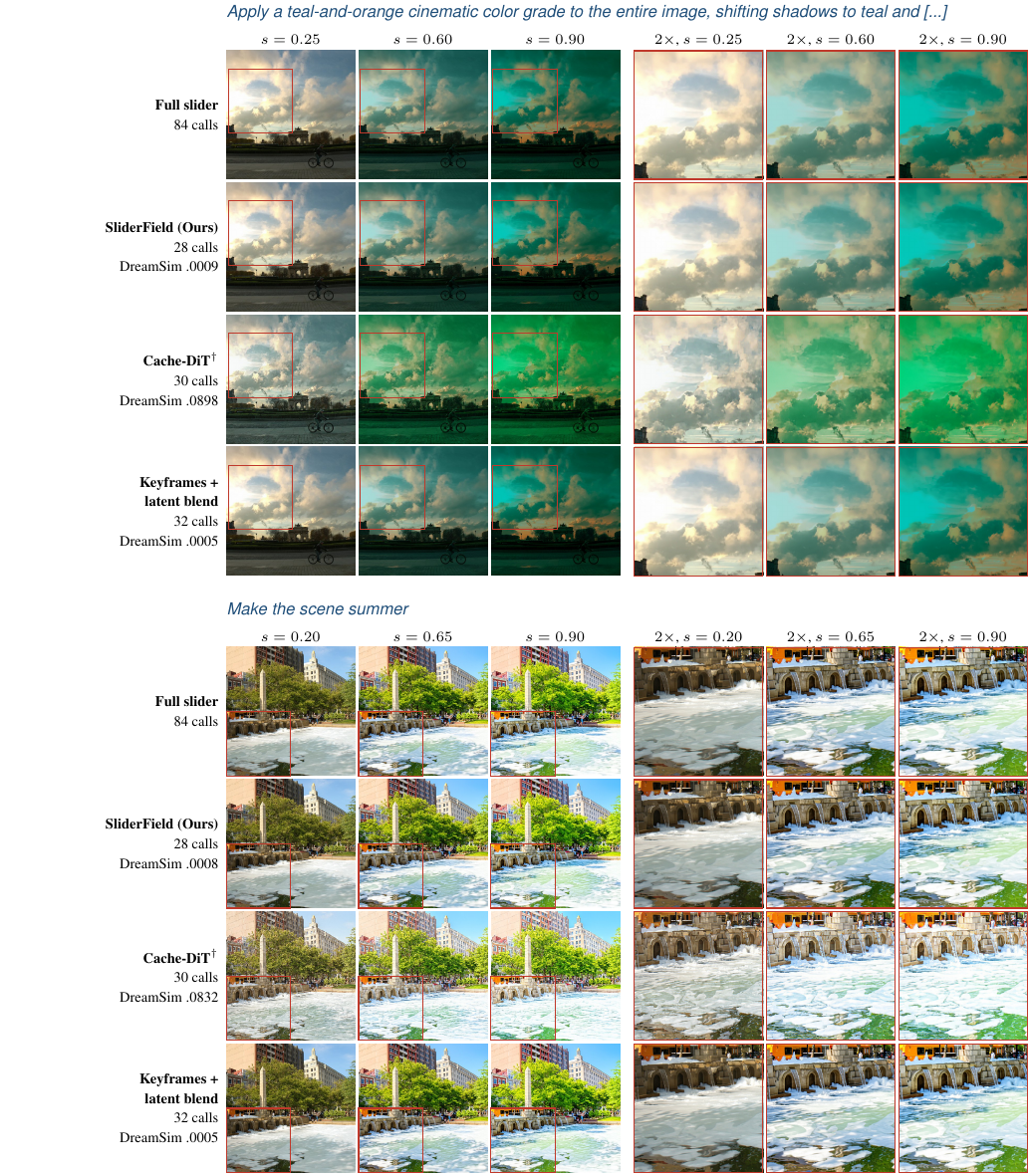}
\caption{\textbf{\sUB at $3\times$ fewer model calls.} Two test sliders. Rows: the full slider, \ours,
Cache-DiT$^{\dagger}$ (the only cache that reaches $3\times$, beyond its presets) and keyframes + latent blend ($K=8$),
with model calls and mean DreamSim to the full slider (calls per slider: 84 / 28 / 30 / 32). Left: three strengths; right: $2\times$ zoom of the red box at the same strengths. Cache-DiT$^{\dagger}$ shifts the color grade to green
and redraws the clouds (top) and the water (bottom); the latent blend stays close to the full slider, as in \cref{tab:main}.}
\label{fig:gal_ub}
\end{figure*}

\begin{figure*}[p]
\centering
\includegraphics[width=\textwidth]{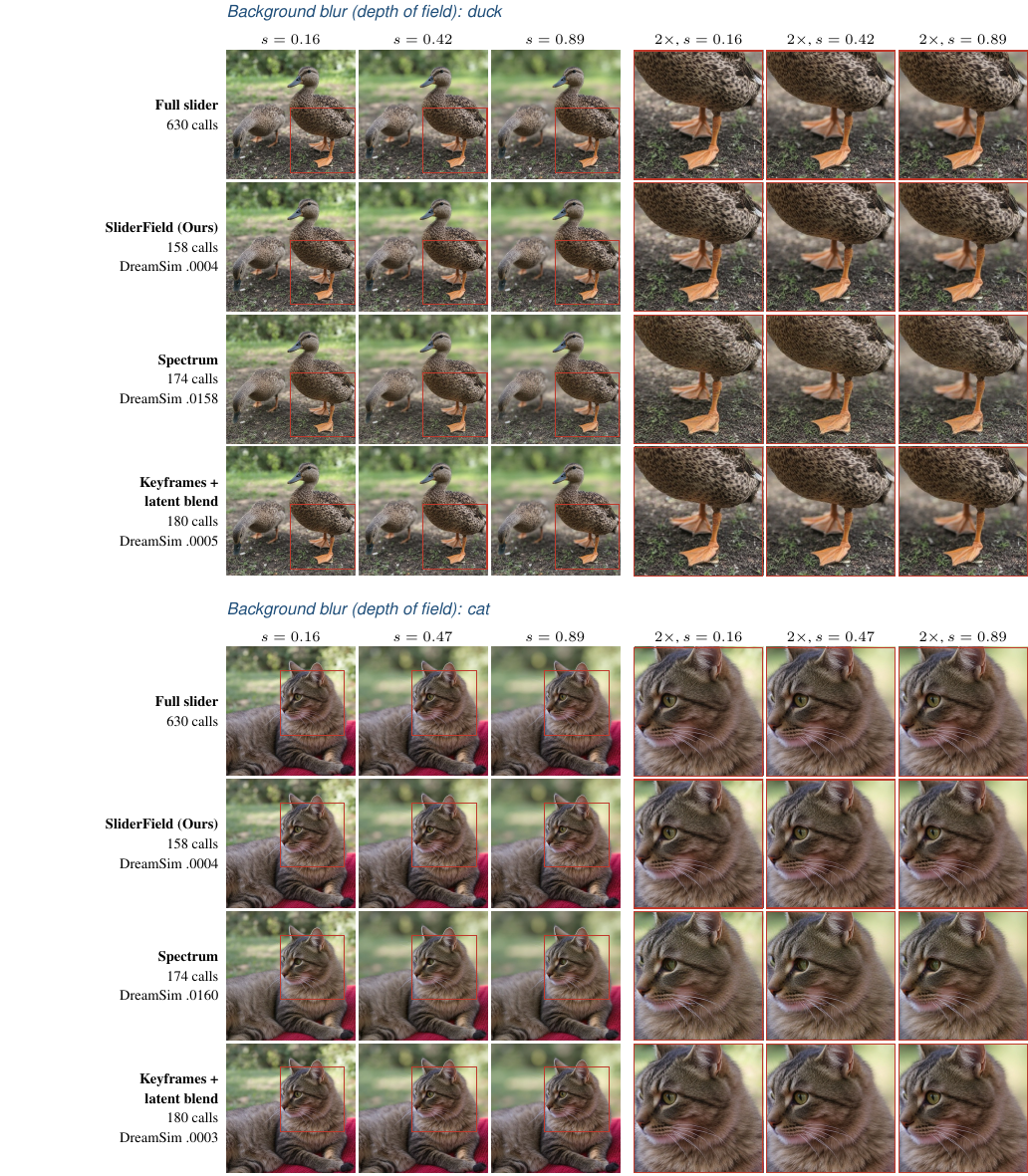}
\caption{\textbf{\sDoF at $4\times$ fewer model calls.} Two test sliders. Rows: the full slider, \ours,
Spectrum (the best matched cache) and keyframes + latent blend ($K=5$), with model calls and mean DreamSim to the full slider (calls per slider, including the
shared pivot trajectory: 630 / 158 / 174 / 180). Left: three strengths; right: $2\times$ zoom of the red box at the same strengths. Spectrum changes fine texture, the feathers of the duck and
the fur and the eye of the cat; as in \cref{tab:main}, the latent blend is close to the full slider.}
\label{fig:gal_dof}
\end{figure*}

\begin{figure*}[p]
\centering
\includegraphics[width=\textwidth]{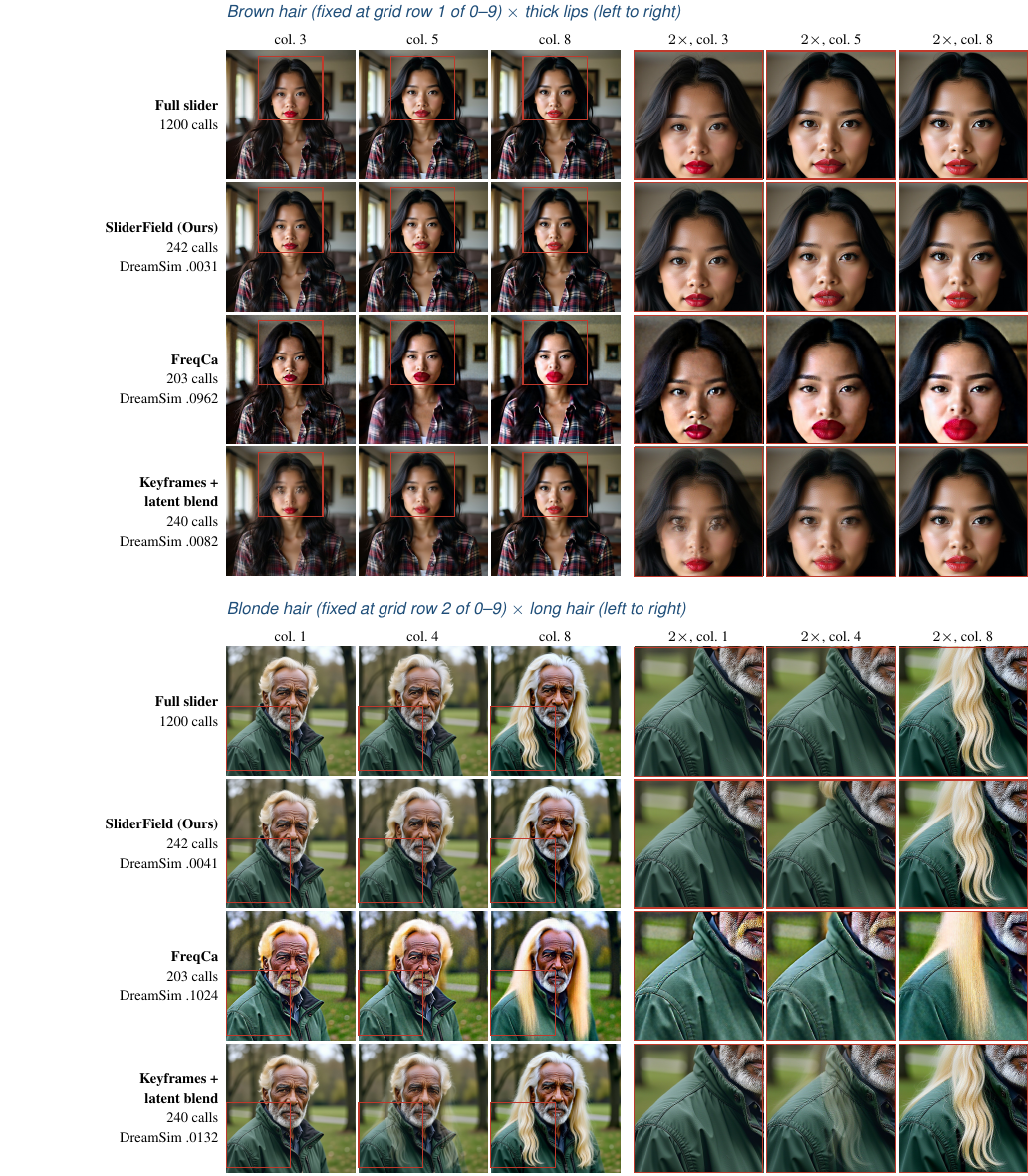}
\caption{\textbf{\sFace at $5\times$ fewer model calls.} Two test sliders. Each is one row of its $10{\times}10$
grid at three columns, with a $2\times$ zoom of the red box on the right. Rows: the full slider, \ours, FreqCa and keyframes +
latent blend ($5{\times}4$ keyframes), with model calls and mean DreamSim to the full slider (calls per grid: 1200 / 242 / 203 / 240). The latent blend is a double
exposure of neighboring keyframes: doubled eyes at column 3 (top) and see-through long hair over the jacket at column 4
(bottom). FreqCa exaggerates the lips (top) and changes the color and texture of the hair and the beard (bottom).}
\label{fig:gal_faces}
\end{figure*}

\begin{figure*}[p]
\centering
\includegraphics[width=\textwidth]{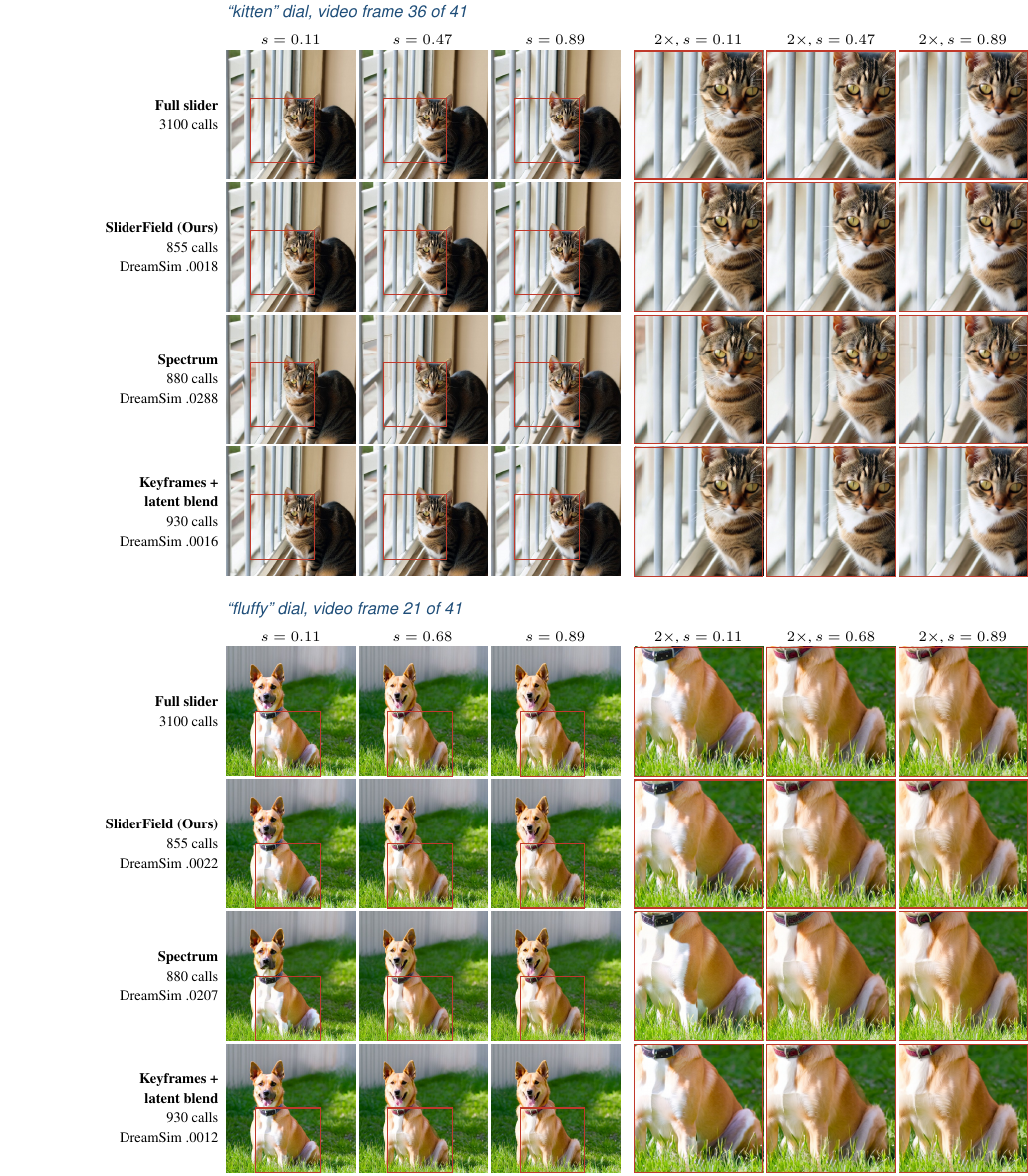}
\caption{\textbf{\sVid at $4\times$ fewer model calls.} Two test sliders. One ``kitten'' and one ``fluffy''
slider, each at one video frame. Rows: the full slider, \ours, Spectrum (a matched cache) and keyframes + latent blend ($K=6$), with model calls and mean DreamSim to the full slider (calls per slider: 3100 / 855 /
880 / 930). Left: three strengths; right: $2\times$ zoom of the red box at the same strengths. Spectrum redraws the face and the chest markings of the cat (top) and the chest and legs of the dog
(bottom, $s=0.11$).}
\label{fig:gal_video}
\end{figure*}

This gallery complements \cref{fig:teaser,fig:strips} with the three-way comparison of \cref{sec:results}.
\Cref{fig:gal_l8,fig:gal_g24,fig:gal_ub,fig:gal_dof,fig:gal_faces,fig:gal_video} show two test sliders of each setting at
its main speed-up, rendered by the full slider, by \ours, by a matched cache, and by keyframes + latent blend
at about the same number of model calls. We chose sliders on which \ours stays close to the full slider and a
baseline fails visibly in the zoomed region. Each slider
shows three strengths on the left and, on the right, a $2\times$ zoom (nearest neighbor) of the red box at the same three
strengths, with the same box in every row. Next to each row are its model calls and its DreamSim to the full slider, the
mean over all strengths of that slider. The zoom shows failure modes that the means of \cref{tab:main} average out; the
Limitations (\cref{sec:conclusion}) discuss the artifacts of \ours itself.

\paragraph{Slider in \cref{fig:teaser}.}\phantomsection\label{app:fig1sel} %
The slider in \cref{fig:teaser} is an illustration on a stock photograph and is not one of the test sliders; it enters no
reported number. In its call maps, the full slider makes 1008 calls (21 strengths, 24 steps, two calls per step with
guidance), \ours 242, FreqCa, the best cache, 252, and the keyframes with a latent blend 240.

\end{document}